\documentclass[10pt,twocolumn,letterpaper]{article}
\PassOptionsToPackage{table}{xcolor}
\usepackage[pagenumbers]{cvpr}
\usepackage{booktabs,pifont}
\usepackage{multirow}
\usepackage{makecell}
\usepackage{pgf} %
\usepackage[most]{tcolorbox}
\usepackage{needspace}
\usepackage{placeins} %
\usepackage{algorithm,algpseudocode}
\definecolor{actTableHighlight}{HTML}{EAF2F8}
\definecolor{actTableReference}{HTML}{F3F7FB}
\definecolor{actPromptInk}{HTML}{263B51}
\definecolor{actPromptLine}{HTML}{A7B3BF}
\definecolor{actPromptBack}{HTML}{F8F9FB}
\definecolor{actPromptTitle}{HTML}{EAF0F5}
\definecolor{actPromptMuted}{HTML}{5B6570}
\tcbset{actprompt/.style={enhanced,breakable,
  colback=actPromptBack,colframe=actPromptLine,colbacktitle=actPromptTitle,
  coltitle=actPromptInk,fonttitle=\small\bfseries,
  fontupper=\fontsize{9.2}{11.3}\selectfont\rmfamily,
  boxrule=0.45pt,arc=1.3mm,boxsep=0pt,
  left=9pt,right=9pt,top=8pt,bottom=8pt,toptitle=5pt,bottomtitle=5pt,
  before skip=9pt,after skip=10pt,
  before upper={\raggedright\setlength{\parindent}{0pt}\setlength{\parskip}{2pt}},
  pad at break*=3pt}}
\newcommand{\actpromptmeta}[3]{%
  {\normalfont\fontsize{8.3}{10.3}\selectfont
   \textcolor{actPromptInk}{\textbf{#1}}\par
   \textbf{Runtime input:} #2\par
   \textbf{Response:} #3\par}
  \smallskip\hrule height 0.3pt\smallskip}

\usepackage{amsmath,amsfonts,bm}
\usepackage{graphicx,caption}
\definecolor{okgreen}{HTML}{1B7F3B}
\definecolor{nored}{HTML}{B3261E}
\newcommand{\yes}{\textcolor{okgreen}{\ding{51}}}
\newcommand{\no}{\textcolor{nored}{\ding{55}}}
\usepackage{url}
\usepackage{amssymb}
\newcommand{\METHODNAME}{ACT}

\definecolor{cvprblue}{rgb}{0.21,0.49,0.74}
\usepackage[breaklinks,colorlinks,allcolors=cvprblue]{hyperref}
\hypersetup{
  pdftitle={Make Room for the Text: Self-Evolving Agentic Text–Scene Co-Design for Informative Video Generation},
  pdfauthor={Zhenbang Du, Yang Jiao, Manan Biyani, Wenke Lee, Yan Gao}
}

\title{Make Room for the Text: Self-Evolving Agentic Text–Scene Co-Design for Informative Video Generation}

\author{%
  Zhenbang Du$^{1,*}$\quad Yang Jiao$^{2}$\quad Manan Biyani$^{2}$\quad Wenke Lee$^{1}$\quad Yan Gao$^{2}$\\[4pt]
  {\normalsize $^{1}$Georgia Institute of Technology\qquad $^{2}$Amazon}%
}

\begin{document}
\twocolumn[{%
\renewcommand\twocolumn[1][]{#1}%
\maketitle
\begin{center}
    \centering
    \captionsetup{type=figure}
    \includegraphics[width=\textwidth]{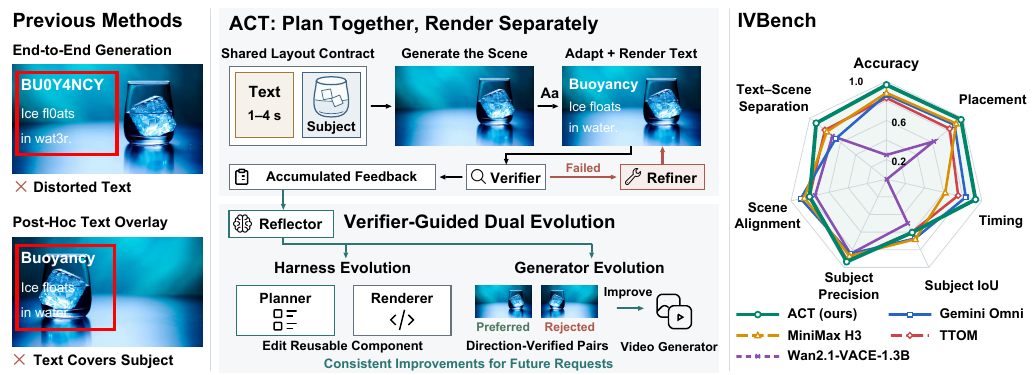}
    \captionof{figure}{\textbf{ACT: text--scene co-design with dual evolution.}
ACT plans text and scene together, renders them separately, and uses verifier feedback for both video repair and persistent system evolution. On IVBench, ACT achieves strong text control and text--scene coordination.}
    \label{fig:teaser}
\end{center}%
}]
\begingroup
\renewcommand{\thefootnote}{\fnsymbol{footnote}}
\footnotetext[1]{Work done during an internship at Amazon.}
\endgroup

\begin{abstract}
Informative videos, such as tutorials, advertisements, and public-service videos, combine visual content and on-screen text to deliver specific messages.
Generating such videos requires exact text to appear at the requested times and locations without obscuring the main subject.
However, current methods often produce incorrect or poorly placed text and fail to coordinate it with the generated scene.
To systematically study this problem, we introduce \textbf{IVBench}, a benchmark across five domains that jointly evaluates on-screen text, scene content and layout, and text--scene coordination.
To improve text--scene coordination, we propose \textbf{ACT}, an agentic framework for text--scene co-design that plans text and scene together but renders them separately.
ACT uses a shared layout contract to reserve space for text and guide subject placement before scene generation.
It then adapts text placement to the generated scene, renders the required strings, and uses verification feedback for targeted repair.
To reduce recurring errors and enable persistent system improvement, we further make ACT self-evolving through verifier-guided dual evolution, which uses shared execution feedback to update both the harness and the video generator.
Experiments on IVBench show that ACT consistently improves text control and text--scene coordination over strong commercial and open-weight baselines, with further gains from dual evolution.
Compared with the best competing methods, ACT raises timing from 0.831 to 0.933 and text--subject separation from 0.805 to 0.918.
Our project page is at {\urlstyle{same}\url{https://zhenbangdu.github.io/ACT-project-page/}}.
\end{abstract}

\addtocontents{toc}{\protect\setcounter{tocdepth}{-1}}
\section{Introduction}
\label{sec:intro}

Recent video generation models can produce visually compelling videos with complex motion and rich control~\citep{wan2025wan,seedance2026seedance,hacohen2026ltx}. However, visual quality alone is not enough for videos that need to deliver a specific message. Tutorials, advertisements, and public-service videos rely on readable text that appears at the right time and place. The text must convey the intended message while keeping the subject and relevant actions visible.

Meeting these requirements remains challenging. Native video generation synthesizes text and scene together, but may distort characters, change words across frames, or place text over the main subject~\citep{guo2025t2vtextbench}. Post-hoc compositing allows precise control over text content and timing. However, the generated scene may not leave enough room for text in the requested region, so the added text may cover the main subject. The challenge is therefore not text rendering alone, but \emph{text--scene coordination}: the message must remain readable without obscuring the scene  (Fig.~\ref{fig:teaser}).

Existing benchmarks do not fully capture this need for text--scene coordination. They focus on visual text or video composition separately~\citep{fallah2025textinvision,guo2025t2vtextbench,sun2025t2v}, without jointly assessing text readability, timing, placement, and separation from the subject. To fill this gap, we introduce \textbf{IVBench}, a benchmark spanning five informative-video domains. Its seven metrics evaluate on-screen text, scene content and layout, and text--scene coordination. Our evaluation shows that even SOTA video generation models still struggle to fully meet these requirements.

To address these limitations, our key insight is to \emph{plan text and scene together, but render them separately}. Joint planning allows text requirements to guide scene composition, while separate rendering provides precise control over text content and timing. Building on this insight, we propose \textbf{ACT} (\textbf{A}gentic \textbf{C}o-design of \textbf{T}ext and Scene), a multi-agent framework for text--scene co-design. Specifically, ACT uses a shared layout contract to jointly plan subject placement and reserve space for text before scene generation, where the contract guides scene generation. ACT then uses scene-aware compositing to adjust the text layout based on the subject's position and the available space in the generated video. A deterministic renderer adds the required strings at their requested times. Since the generated scene may not fully follow the contract, ACT verifies the text, scene, and their interaction, then uses detected mismatches to guide targeted refinement. The shared contract establishes how text and scene should fit together, while verification and refinement address the gap between the plan and the generated result.

However, repairing individual videos leaves the system itself unchanged, so similar mistakes may recur across requests. To learn from these recurring failures, we make ACT \emph{self-evolving} through \textbf{verifier-guided dual evolution}, where a unified \textbf{Reflector} drives the evolution of both the harness and the generator. Given verifier feedback and failure evidence, the Reflector plays two complementary roles. First, it proposes improvements to the planning and rendering strategies, allowing the harness to better coordinate text and scene in future requests. Second, it turns diagnosed spatial failures into \emph{direction-verified preference pairs} for generator adaptation, so the generator learns to better follow the shared layout contract. The updated harness and generator are then applied to subsequent requests, whose new feedback supports further evolution. In this way, verification not only repairs individual outputs, but also provides the feedback signal that continuously improves the overall system. Experiments show that ACT consistently improves text control and text--scene coordination over strong commercial and open-weight baselines, with further gains from verifier-guided dual evolution.

In summary, our contributions are:
\begin{itemize}
    \item We construct \textbf{IVBench}, a benchmark across five informative-video domains that jointly evaluates on-screen text, scene content and layout, and text--scene coordination.

    \item We propose \textbf{ACT}, a multi-agent framework that combines joint text--scene planning through a shared layout contract with separate rendering and verifier-guided refinement.

    \item We introduce \textbf{verifier-guided dual evolution}, which couples harness and generator updates through shared execution feedback, extending verification from individual video repair to persistent system improvement.
\end{itemize}

\begin{figure*}[t]
\centering
\includegraphics[width=\linewidth]{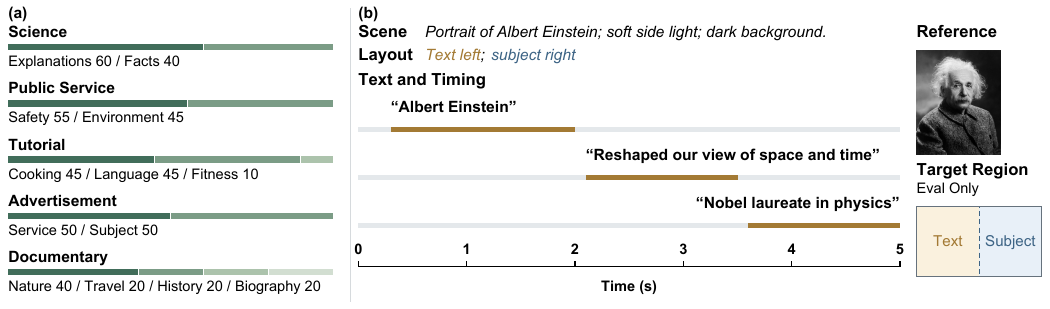}
\caption{\textbf{Overview of IVBench.}
\textbf{(a)} Five domains with $100$ samples each.
\textbf{(b)} A sample with generation inputs and evaluation-only target regions.}
\label{fig:composition}
\vspace{-12pt}
\end{figure*}

\section{Related Work}

\paragraph{Visual text generation and evaluation.}
Visual text generation has been studied mainly in images. TextDiffuser uses character-level masks, GlyphControl conditions on rendered glyph images, AnyText supports multilingual generation and editing, and TextDiffuser-2 uses language-model reasoning to plan layouts and improve rendering~\citep{chen2023textdiffuser,yang2023glyphcontrol,tuo2024anytext,chen2024textdiffuser2}. For videos, Text-Animator controls text appearance and motion across frames, while KineTy focuses on animated letterforms~\citep{liu2024textanimator,park2024kinety}. General-purpose benchmarks such as VBench and VBench-2.0 evaluate video generation across many quality and faithfulness dimensions~\citep{huang2024vbench,zheng2025vbench}, but do not assess on-screen text. Existing benchmarks cover different parts of this problem: TextInVision evaluates generated image text, T2VTextBench measures video text fidelity and temporal consistency, and ViTeX-Bench evaluates text replacement in existing videos~\citep{fallah2025textinvision,guo2025t2vtextbench,vitexbench2026}. T2V-CompBench evaluates broader video composition, while MME-VideoOCR studies text reading and reasoning in existing videos~\citep{sun2025t2v,shi2026mme}. However, they do not jointly test whether text is readable, appears at the requested time and location, and remains separate from the main subject. IVBench evaluates these requirements together.

\paragraph{Structured and agentic video generation.}
Some related works improve video controllability through planning, structured controls, and test-time feedback. LLM-grounded Video Diffusion and VideoDirectorGPT derive layouts or scene plans, while VideoTetris and Boximator introduce spatiotemporal controls for objects and motion~\citep{lian2024lvd,lin2024videodirectorgpt,tian2024videotetris,wang2024boximator}. Frame Guidance and TTOM emphasize test-time control; GenMAC, VideoRepair, and VISTA use planning, verification, repair, or feedback; Code2Video takes a programmatic route to educational video generation~\citep{jang2026frameguidance,qu2026ttom,huang2026genmac,lee2026videorepair,do2026vista,chen2026code2video}. These methods make scene generation more controllable and allow outputs to be refined after generation. ACT instead focuses on coordinating required text with the generated scene through a shared text--scene contract, scene-aware compositing, and deterministic rendering.

\paragraph{Harness evolution and preference learning.}
Recent work has explored how agent systems can improve their prompts, components, and workflows from execution feedback. Promptbreeder, Automated Design of Agentic Systems, AFlow, and PACE optimize prompts, reusable agent components, or persistent workflows through iterative evaluation and refinement~\citep{fernando2024promptbreeder,hu2025adas,zhang2025aflow,ling2026pace}. In parallel, feedback-based learning has been used to adapt generative models to task-specific objectives~\citep{wallace2024diffusiondpo,du2024towards,chen2025ctr}, while VideoDPO and Flow-DPO extend preference learning to video generation~\citep{liu2025videodpo,liu2026improving}. Another line of work jointly optimizes the external harness and the underlying model or policy. Co-Harness~\citep{chen2026co}, HarnessForge~\citep{chen2026harnessforge}, and the concurrent Evo$^2$~\citep{xu2026evo} explore this direction for LLM agents. For video, CineForge evolves production policies across stories and SPIRAL post-trains the generator with critic rewards~\citep{liu2026cineforge,yang2026spiral}. ACT instead co-evolves the planning and rendering harness and the video generator from shared verifier feedback for text--scene coordination.

\section{IVBench}
\label{sec:bench}
\label{sec:bench-firewall}

We introduce \textbf{IVBench}, a benchmark for informative video generation.
The task requires a system to generate the requested scene and present readable text at specified times and locations, without covering the main subject.
Unlike existing benchmarks that assess visual text or video composition separately, IVBench jointly evaluates \emph{on-screen text}, \emph{scene content and layout}, and \emph{text--scene coordination} (Fig.~\ref{fig:composition} and Table~\ref{tab:bench-comparison}).

\begin{table}[t]
\centering
\caption{\textbf{Comparison with related benchmarks} on text legibility, placement, and text--subject separation. Underst. = understanding; Gen. = generation; Edit. = editing.}
\label{tab:bench-comparison}
\renewcommand{\arraystretch}{1.08}
\small
\setlength{\tabcolsep}{3.5pt}
\begin{tabular}{@{}l l ccc@{}}
\toprule
\multirow{2}{*}{\textbf{Benchmark}} & \multirow{2}{*}{\textbf{Task}} &
\multicolumn{3}{c}{\textbf{Evaluation Criteria}} \\
\cmidrule(lr){3-5}
& & Legib. & Place. & Separ. \\
\midrule
MME-VideoOCR~\citep{shi2026mme} & Video Underst. & \no & \no & \no \\
TextInVision~\citep{fallah2025textinvision} & Image Gen. & \yes & \no & \no \\
T2V-CompBench~\citep{sun2025t2v} & Video Gen. & \no & \no & \no \\
T2VTextBench~\citep{guo2025t2vtextbench} & Video Gen. & \yes & \no & \no \\
ViTeX-Bench~\citep{vitexbench2026} & Video Edit. & \yes & \no & \no \\
\midrule
\rowcolor{actTableHighlight}
\textbf{IVBench (ours)} & Video Gen. & \yes & \yes & \yes \\
\bottomrule
\end{tabular}
\vspace{-12pt}
\end{table}

\subsection{Composition and Construction}
\label{sec:bench-comp}
\label{sec:bench-constr}

IVBench contains 500 generation requests written from scratch by the authors, with 100 each in \textbf{Science}, \textbf{Public Service}, \textbf{Tutorial}, \textbf{Advertisement}, and \textbf{Documentary} (Fig.~\ref{fig:composition}(a)). Each sample provides a scene description and two to four text events, each specifying an exact string and a display interval on a five-second timeline. Display intervals may overlap, requiring multiple strings to appear together. Optional references include a subject image, a first frame, or a skeleton video.
Spatial annotations specify target regions for text and the subject. Generation models receive qualitative spatial instructions such as ``upper half'' or ``left third''. The corresponding numerical target regions are used only for offline evaluation (Fig.~\ref{fig:composition}(b)). All samples undergo human review and LLM-assisted checks for content compliance and task usability. More construction details are provided in Appendix~\ref{sec:sup-bench}.

\begin{figure*}[!t]
\centering
\includegraphics[width=0.97\linewidth]{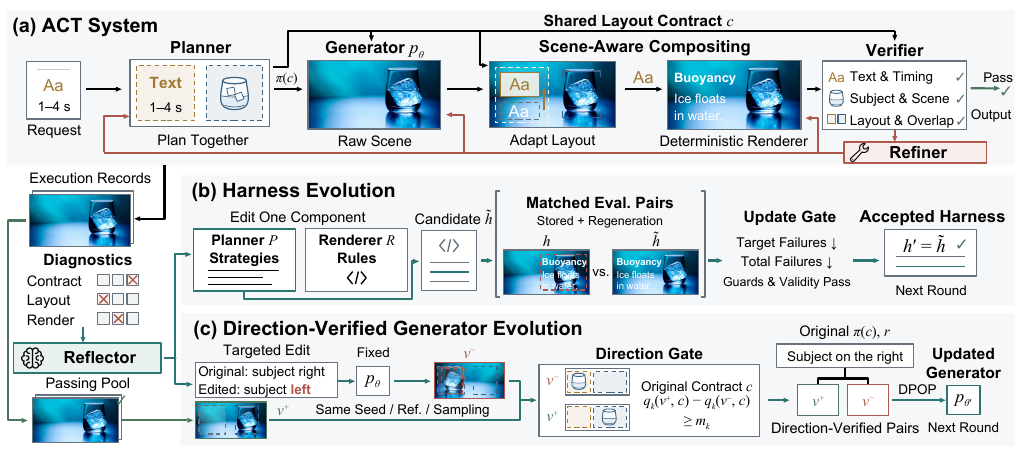}
\caption{\textbf{Overview of ACT.}
\textbf{(a)} Text--scene planning establishes a shared contract that guides scene generation and scene-aware compositing, followed by verification and targeted repair.
\textbf{(b)} Harness evolution uses verifier feedback to propose component-wise updates, which are evaluated through matched comparisons and retained only when targeted diagnostics improve and overall failures decrease.
\textbf{(c)} Generator evolution uses targeted prompt edits and matched generation to construct direction-verified preference pairs, which are used for preference learning under the original prompt.}
\label{fig:method}
\vspace{-12pt}
\end{figure*}

\subsection{Metrics}
\label{sec:bench-axes}

IVBench reports seven metrics in three groups, covering text requirements, scene requirements, and their spatial interaction.

\textbf{On-screen text.}
\textit{Text accuracy} measures character-level agreement between OCR results and required strings during their requested display intervals.
\textit{Placement} measures how accurately the rendered text follows the requested spatial region.
\textit{Timing} measures temporal intersection-over-union (IoU) between detected and requested display intervals, penalizing both missing text and text shown outside its requested interval.

\textbf{Scene.}
\textit{Subject IoU} measures how well the detected subject matches its target region using IoU.
\textit{Subject precision} measures the fraction of the detected subject that lies within the target region.
Together, these metrics capture both subject placement and how well the subject stays within its target region.
\textit{Scene alignment} measures how well the generated scene matches the scene description. Specifically, a VLM evaluates a set of visual claims extracted from the description over sampled frames.

\textbf{Text--scene coordination.}
\textit{Separation} measures how well the detected text and subject bounding boxes remain spatially separate during the requested display intervals.
Their intersection is normalized by both the text and subject areas, and the 95th percentile emphasizes severe overlap while reducing sensitivity to isolated outlier frames.

All scores lie in $[0,1]$, with higher values indicating better performance.
Measurements are first aggregated within each sample across key frames, then averaged over samples. Detailed equations and evaluation settings are provided in Appendix~\ref{sec:sup-bench}.
In a blinded study on 50 videos from five methods, all seven metrics correlate positively with the mean ratings of three human raters (Spearman $\rho=0.45$--$0.77$; Appendix~\ref{sec:app-human-study}).

\section{Method}
\label{sec:method}

ACT combines \emph{text--scene co-design} with \emph{verifier-guided dual evolution} (Fig.~\ref{fig:method}).

\subsection{Text--Scene Co-design with a Layout Contract}
\label{sec:m-contract}

An informative-video request is $x=(d,\mathcal{T},\tau,\ell,r)$, consisting of a scene description $d$, required strings $\mathcal{T}$, display intervals $\tau$, qualitative spatial instructions $\ell$, and an optional reference $r$.
Given $x$, the \textbf{Planner} jointly plans the scene and text, including their visual style and spatial arrangement.
It reserves space for $\mathcal{T}$ and plans the subject's position accordingly, producing a shared layout contract:
\begin{align}
c =
\left(
\mathcal{T},\tau,R_{\mathrm{text}},R_{\mathrm{subj}},\sigma,q
\right),
\label{eq:contract}
\end{align}
where $R_{\mathrm{text}}$ and $R_{\mathrm{subj}}$ are the planned text and subject regions, $\sigma$ describes the scene, and $q$ identifies the subject.
The Planner then converts $c$ into a scene-generation prompt $\pi(c)$.
This prompt describes the scene $\sigma$ and subject $q$, and expresses the spatial arrangement defined by $R_{\mathrm{text}}$ and $R_{\mathrm{subj}}$ in natural language.
Conditioned on $\pi(c)$ and the optional reference $r$, the generator produces a raw scene $v\sim p_\theta(\cdot\mid\pi(c),r)$.

\subsection{Scene-Aware Compositing and Deterministic Rendering}
\label{sec:m-render}

The generated scene $v$ may not faithfully follow the contract $c$.
We therefore introduce \textbf{scene-aware compositing (SA)} to adapt text placement to the actual video.
The Planner inspects sampled frames to locate the subject $q$ and identify clear, stable regions suitable for text.
Then it creates an HTML overlay for $\mathcal{T}$ within $R_{\mathrm{text}}$. A deterministic HTML-based renderer~\citep{liu2026posterverse} composites the text overlay onto $v$ according to $\tau$, producing the video $y$.
During this process, the renderer fits text within $R_{\mathrm{text}}$ and improves legibility. Implementation details are provided in Appendix~\ref{sec:app-sa}.

\subsection{Verification and Instance-Level Repair}
\label{sec:m-refine}

The \textbf{Verifier} checks $y$ against the request $x$ and contract $c$, combining rule-based text and geometry checks with VLM-based visual inspection.
Text checks assess correctness against $\mathcal{T}$, timing against $\tau$, placement within $R_{\mathrm{text}}$, and legibility.
Scene checks assess the position of subject $q$ relative to $R_{\mathrm{subj}}$ and whether the scene matches $\sigma$.
The Verifier also checks text--subject overlap. These checks identify failed requirements and the affected regions or intervals. Based on this feedback and preset routing rules, the \textbf{Refiner} then adjusts the overlay on $v$, revises the scene prompt and regenerates under the same $c$, or revises an infeasible $c$ before regeneration.
Each result is verified again.
Algorithm~\ref{alg:act-online} gives the repair routes, budgets, and stopping rules.

\subsection{Verifier-Guided Dual Evolution}
\label{sec:m-levels}

Instance-level repair changes the current output but leaves the harness and generator unchanged.
To learn from recurring failures, we introduce \textbf{verifier-guided dual evolution} (Fig.~\ref{fig:method}).
As requests are processed, ACT accumulates execution feedback.
Once sufficient records are collected, the \textbf{Reflector} uses this feedback to guide updates to the harness $h$ and generator $p_\theta$.
The retained updates $(h',\theta')$ are then applied to subsequent requests, whose executions provide new feedback for further evolution.
Algorithm~\ref{alg:act-dual-evolution} gives the full procedure.

\subsubsection{Harness Evolution}
\label{sec:m-harness}

The harness $h=(P,R)$ consists of the Planner's contract-planning and text-layout strategies $P$ and the Renderer's text presentation rules $R$.
Given verifier feedback and failure evidence, the \textbf{Reflector} selects a planning or rendering component to evolve, producing a candidate harness $\tilde{h}$.
The candidate $\tilde{h}$ is compared with the current harness $h$ on the same development subset by rerunning the affected planning or rendering step on stored videos.
For generation-planner updates, candidates that pass this initial evaluation are further validated on a held-out subset by regenerating videos under matched generation settings.

Let $j\in\mathcal{J}$ index the verifier diagnostics and $j^\star$ the targeted one.
We require the target to improve and the total number of failures to decrease:
\begin{equation}
e_{j^\star}(\tilde{h}) < e_{j^\star}(h)
\quad\text{and}\quad
\sum_{j\in\mathcal{J}} N_j
\left[e_j(\tilde{h}) - e_j(h)\right] < 0,
\label{eq:harness-admission}
\end{equation}
where $e_j(h)$ is the failure rate and $N_j$ the number of evaluated samples for diagnostic $j$.
The second condition and per-diagnostic regression bounds (Appendix~\ref{sec:sup-agent-evolution}) form the non-target guard.
Accepted changes are retained in $h'$.

\subsubsection{Generator Evolution}
\label{sec:m-generator-training}

Harness evolution improves the reusable planning and rendering strategies but leaves the generator unchanged.
To improve scene generation itself, the \textbf{Reflector} further converts the same verifier feedback into \textit{direction-verified preference pairs} for adapting $p_\theta$.
For an execution that passes verification, its raw scene is used as the positive sample $v^+$.
The Reflector then selects a recurring spatial failure identified from the accumulated execution feedback and applies a targeted edit to the corresponding generation prompt, producing a candidate negative $v^-$ under matched generation conditions.

To ensure preference pairs provide a reliable training signal for the diagnosed spatial failure, we introduce a \textit{direction gate} under the original contract $c$.
Let $k\in\mathcal{K}$ index the spatial diagnostics and $q_k(v,c)$ denote the corresponding score, where higher values indicate better performance.
A pair is retained only if
\begin{align}
q_k(v^+,c)-q_k(v^-,c)\geq m_k,
\label{eq:pair-admission}
\end{align}
where $m_k$ is the margin required for diagnostic $k$.
This retains pairs with the intended spatial ordering, forming direction-verified preferences.
To keep the preference signal aligned with the original request, the edited prompt is used only to generate $v^-$, while both scenes are conditioned on the original prompt $\pi(c)$ during training~\citep{liu2025videodpo}.

The generator is then adapted on $\mathcal{D}_{\mathrm{pref}}$ using DPOP~\citep{pal2024smaug}.
Using a frozen copy of the initial generator $p_{\theta_0}$ as the reference $p_{\mathrm{ref}}$ throughout evolution, let
$s_\theta^\pm=\log\frac{p_\theta(v^\pm\mid a)}{p_{\mathrm{ref}}(v^\pm\mid a)}$
for the original conditioning $a=(\pi(c),r)$.
The training objective is
\begin{equation}
\begin{split}
\mathcal{L}_{\mathrm{DPOP}}(\theta)
={}&
-\mathbb{E}_{\mathcal{D}_{\mathrm{pref}}}
\big[
\log \operatorname{sigmoid}
\big(
\beta
\big(
s_\theta^+-s_\theta^-
\\
&\qquad
-\lambda[-s_\theta^+]_+
\big)
\big)
\big],
\end{split}
\label{eq:dpop}
\end{equation}
where $[z]_+=\max(0,z)$.
The objective favors $v^+$ over $v^-$ while alleviating degradation of the preferred sample relative to the reference.
Additional training details are provided in Appendix~\ref{sec:sup-dpop}.

\begin{table*}[t]
\centering
\caption{\textbf{IVBench results.} Best per column is \textbf{bold} and second is \underline{underlined}.}
\label{tab:main}
\renewcommand{\arraystretch}{1.08}
\small
\begin{tabular}{@{}lccccccc@{}}
\toprule
\multirow{2}{*}{\textbf{Method}}
  & \multicolumn{3}{c}{\textbf{Text}}
  & \multicolumn{3}{c}{\textbf{Scene}}
  & \textbf{Coordination} \\
\cmidrule(lr){2-4}\cmidrule(lr){5-7}\cmidrule(l){8-8}
  & Accuracy & Placement & Timing & IoU & Precision & Alignment & Separation \\
\midrule
\multicolumn{8}{@{}l}{\emph{Proprietary generators}}\\
Gemini Omni & 0.863 & 0.889 & \underline{0.831} & \underline{0.672} & 0.847 & \textbf{0.898} & 0.663 \\
Kling~3.0 & 0.541 & 0.892 & 0.177 & 0.665 & 0.885 & \underline{0.873} & 0.757 \\
Seedance~2.0 & 0.855 & 0.897 & 0.676 & 0.633 & 0.860 & 0.739 & 0.706 \\
Wan-3.0 & 0.851 & 0.903 & 0.737 & 0.651 & 0.818 & 0.867 & 0.639 \\
\multicolumn{8}{@{}l}{\emph{Open-weight generators}}\\
SANA-Video & 0.176 & 0.438 & 0.002 & 0.547 & 0.657 & 0.765 & 0.454 \\
Wan2.1-VACE-1.3B & 0.247 & 0.618 & 0.004 & 0.501 & 0.846 & 0.747 & 0.706 \\
LongCat-Video & 0.276 & 0.831 & 0.002 & 0.594 & 0.827 & 0.793 & 0.726 \\
CogVideoX1.5-5B & 0.113 & 0.336 & 0.000 & 0.476 & 0.658 & 0.675 & 0.289 \\
LTX-Video-2.3 & 0.617 & 0.904 & 0.163 & 0.636 & 0.816 & 0.811 & 0.655 \\
HunyuanVideo-1.5 & 0.613 & 0.558 & 0.318 & 0.532 & 0.677 & 0.791 & 0.455 \\
Wan2.2-14B & 0.638 & \underline{0.915} & 0.175 & 0.624 & 0.864 & 0.801 & \underline{0.805} \\
MiniMax H3 & \underline{0.881} & 0.911 & 0.616 & \textbf{0.680} & 0.870 & 0.860 & 0.779 \\
\multicolumn{8}{@{}l}{\emph{Structured / test-time generation + request-aware overlay}}\\
LVD & 0.866 & 0.873 & 0.742 & 0.470 & 0.715 & 0.384 & 0.541 \\
GenMAC & 0.872 & 0.878 & 0.745 & 0.590 & 0.764 & 0.648 & 0.507 \\
EvoSearch & 0.814 & 0.842 & 0.783 & 0.538 & 0.721 & 0.771 & 0.452 \\
TTOM & 0.830 & 0.826 & 0.751 & 0.600 & \underline{0.921} & 0.807 & 0.804 \\
\multicolumn{8}{@{}l}{\emph{Video-text editing}}\\
ViTeX-Edit-14B & 0.253 & 0.515 & 0.087 & 0.508 & 0.745 & 0.694 & 0.522 \\
\midrule
\rowcolor{actTableHighlight}
\textbf{\METHODNAME~(Ours)} & \textbf{0.963} & \textbf{0.974} & \textbf{0.933} & 0.605 &
  \textbf{0.936} & 0.805 & \textbf{0.918} \\
\bottomrule
\end{tabular}
\end{table*}

\begin{figure*}[!ht]
  \centering
  \includegraphics[width=\linewidth]{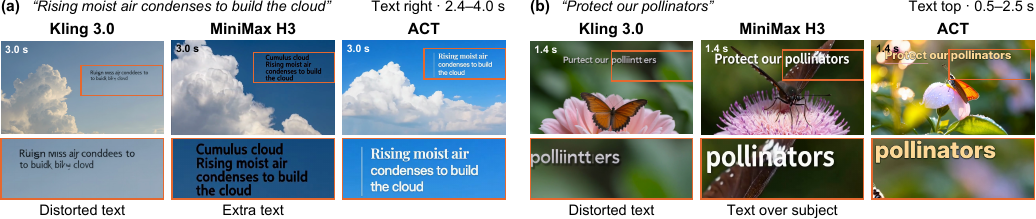}
\caption{\textbf{Qualitative comparisons with representative baselines.} More examples are in Appendix~\ref{sec:app-evolution-cases}.}
  \label{fig:qualitative-cases}
  \vspace{-12pt}
\end{figure*}

\section{Experiments}

\subsection{Experimental Settings}

\textbf{Benchmark and baselines.}
We evaluate ACT on IVBench against end-to-end video generators, structured/test-time generation methods, and video-text editing baselines~\citep{team2025kling,chen2026sana,seedance2026seedance,vace,team2025longcat,yang2024cogvideox,vitexbench2026,lian2024lvd,huang2026genmac,qu2026ttom,he2025scaling}.
LVD, GenMAC, TTOM, and EvoSearch use the same request-aware overlay for text rendering.
Full baseline settings are provided in Appendix~\ref{sec:app-baseline-settings}.

\textbf{Implementation details.}
ACT uses Wan2.1-VACE-1.3B~\citep{wan2025wan,vace} to generate $832\times480$ videos with 81 frames at 16 fps.
We use 50 sampling steps, guidance and shift of 5.0, and context scale 1.0, with Claude Opus 4.8 for the agents.
For each request, ACT generates one initial scene, allows up to two layout repairs, and at most one scene regeneration.
DPOP uses $\beta=600$ and $\lambda=0.1$.
We perform evolution for 40 rounds on a separate pool of $\sim$3,000 requests disjoint from IVBench.
The online Verifier uses EasyOCR and Claude Opus~4.8, which are independent of the IVBench evaluators (PP-OCRv6~\citep{zhang2026pp}, Grounding-DINO~\citep{liu2024grounding} with SAM~2.1~\citep{ravi2025sam}, and Gemini 2.5 Flash~\citep{comanici2025gemini}).

\begin{table*}[t]
\centering
\caption{\textbf{Ablation study on the fixed 200-item IVBench subset.} Base ACT uses the original harness and vanilla VACE-1.3B.}
\label{tab:ablation-system}
\renewcommand{\arraystretch}{1.08}
\small
\begin{tabular}{@{}lccccccc@{}}
\toprule
\multirow{2}{*}{\textbf{Variant}}
  & \multicolumn{3}{c}{\textbf{Text}}
  & \multicolumn{3}{c}{\textbf{Scene}}
  & \textbf{Coordination} \\
\cmidrule(lr){2-4}\cmidrule(lr){5-7}\cmidrule(l){8-8}
  & Accuracy & Placement & Timing & IoU & Precision & Alignment & Separation \\
\midrule
\multicolumn{8}{@{}l}{\emph{(a) Pipeline baselines}}\\
End-to-end & 0.233 & 0.594 & 0.003 & 0.481 & 0.831 & 0.745 & 0.693 \\
Request-aware overlay & 0.790 & 0.801 & 0.776 & 0.425 & 0.673 & 0.732 & 0.650 \\
Best-of-$4$ & 0.814 & 0.858 & 0.778 & 0.501 & 0.835 & 0.759 & 0.695 \\
\multicolumn{8}{@{}l}{\emph{(b) Component ablations}}\\
\rowcolor{actTableReference}
\textbf{Base ACT} & 0.948 & 0.912 & 0.923 & 0.542 & 0.875 & 0.742 & 0.813 \\
\quad w/o Repair & 0.934 & 0.899 & 0.905 & 0.529 & 0.873 & 0.741 & 0.766 \\
\qquad w/o Repair \& Contract & 0.919 & 0.897 & 0.897 & 0.431 & 0.682 & 0.725 & 0.588 \\
\qquad w/o Repair \& SA & 0.876 & 0.881 & 0.839 & 0.524 & 0.872 & 0.739 & 0.732 \\
\multicolumn{8}{@{}l}{\emph{(c) Dual evolution}}\\
w/ Evolved harness & \textbf{0.964} & 0.962 & 0.919 & 0.543 & 0.879 & 0.755 & 0.875 \\
w/ Adapted generator & 0.951 & 0.924 & 0.909 & 0.579 & 0.913 & 0.762 & 0.856 \\
Independent-then-combine & 0.959 & 0.965 & \underline{0.927} & 0.588 & \underline{0.938} & 0.770 & 0.891 \\
\rowcolor{actTableHighlight}
\textbf{w/ Both (final ACT)} & \underline{0.961} & \textbf{0.981} & \textbf{0.931} &\textbf{ 0.614} & \textbf{0.955} & \textbf{0.781} & \textbf{0.916} \\
\quad w/o Failure exhibits & 0.952 & 0.967 & 0.908 & 0.601 & 0.915 & \underline{0.776} & 0.891 \\
\quad w/ Target-only admission & 0.950 & 0.929 & 0.912 & \underline{0.608} & 0.934 & 0.770 & 0.860 \\
\quad w/o Direction gate & 0.958 & \underline{0.968} & 0.912 & 0.601 & 0.928 & 0.772 & \underline{0.901} \\
\bottomrule
\end{tabular}
\end{table*}

\begin{figure*}[!ht]
  \centering
  \includegraphics[width=\linewidth]{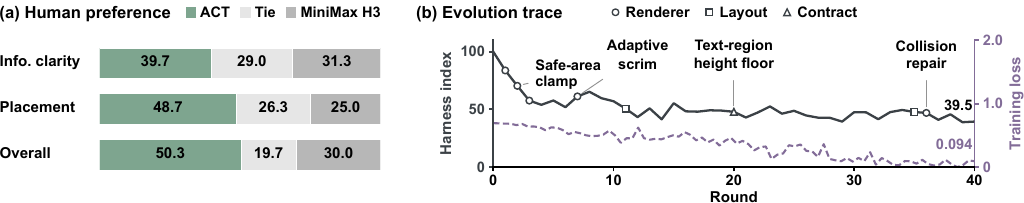}
  \caption{\textbf{Human preference and evolution trace.}
(a) Human preference between ACT and MiniMax H3.
(b) Harness and generator evolution traces.
Markers indicate accepted harness updates (Appendix~\ref{sec:sup-evolution-diagnostics}).}
  \label{fig:human-evolution}
\end{figure*}

\subsection{Benchmarking on IVBench}

Table~\ref{tab:main} shows that ACT delivers strong performance across text fidelity, scene control, and text--scene coordination.
It achieves the best results in text accuracy, placement, timing, subject precision, and separation, with particularly clear gains in timing (0.933 vs.\ 0.831) and separation (0.918 vs.\ 0.805) over the best competing methods.
Compared with its vanilla Wan2.1-VACE-1.3B backbone, ACT improves all seven metrics, demonstrating the effectiveness of the proposed framework beyond the end-to-end generator.

Among proprietary models, Gemini Omni achieves strong scene alignment, while Kling~3.0 shows competitive placement but limited timing control.
Among open-weight models, MiniMax H3 performs strongly across several metrics, reaching 0.881 text accuracy, 0.911 placement, and 0.680 subject IoU.
ACT further improves text accuracy, placement, timing, subject precision, and separation, providing a more balanced result across the joint requirements.

Figure~\ref{fig:qualitative-cases} compares ACT with representative baselines on two cases.
In the cloud example, Kling produces distorted text and H3 has unrequested text, while ACT delivers exact information.
In the butterfly example, Kling again distorts the text and H3 overlaps the text with the butterfly, whereas ACT maintains clearer text--subject separation.

\begin{figure*}[t]
  \centering
  \includegraphics[width=\linewidth]{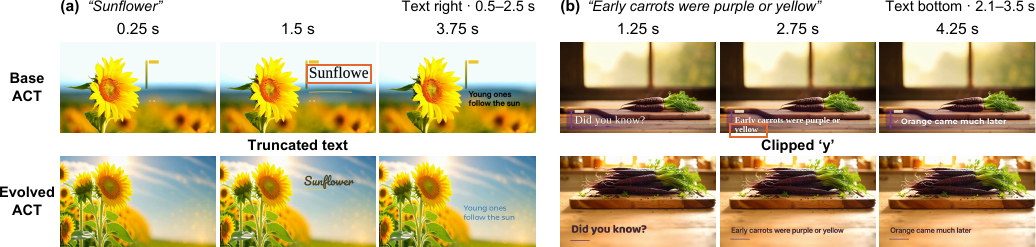}
  \caption{\textbf{Examples before and after evolution} at matched frames. Additional examples are provided in Appendix~\ref{sec:app-evolution-cases}.}
  \label{fig:evolution-cases}
  \vspace{-12pt}
\end{figure*}

\subsection{Ablation Studies}

\paragraph{Pipeline baselines.}
Table~\ref{tab:ablation-system}(a) compares three pipeline baselines built on vanilla VACE-1.3B (Appendix~\ref{sec:app-ablation-settings}).
Request-aware overlay substantially improves text accuracy and timing but remains weak in placement (0.801), while Best-of-$4$ reaches only 0.858 placement and 0.695 separation.
Base ACT improves these scores to 0.912 and 0.813, showing the importance of joint planning and scene-aware compositing beyond post-hoc overlay and best-of-$N$ selection.
Additional Kling studies are provided in Appendix~\ref{sec:commercial-kling-controls}.

\paragraph{Component ablations.}
Table~\ref{tab:ablation-system}(b) evaluates the main components before evolution.
Instance-level repair improves all three text metrics and raises separation from 0.766 to 0.813.
Relative to \emph{w/o Repair}, removing pre-generation contract planning reduces subject IoU, precision, and separation by 0.098, 0.191, and 0.178, respectively.
Replacing SA with request-aware overlay reduces placement from 0.899 to 0.881.
These results show that contract planning mainly improves subject IoU and text--scene coordination, while SA provides precise text placement on the generated scene.

\paragraph{Dual evolution.}
\label{sec:independent-evolution}
Table~\ref{tab:ablation-system}(c) evaluates harness and generator evolution separately and jointly.
Harness evolution mainly improves placement and separation, while generator evolution improves subject IoU, precision, and scene alignment.
Combining both yields gains of 0.069 in placement, 0.072 in subject IoU, 0.080 in precision, and 0.103 in separation over Base ACT.
To isolate the effect of coupling, \emph{independent-then-combine} evolves the harness with the generator fixed and adapts the generator with preference pairs collected under the original harness, combining the two only at evaluation; both settings share the same initialization, request batches and per-component budgets.
Coupled evolution improves six metrics over this variant, most clearly placement, subject IoU, and separation, with comparable text accuracy (0.961 vs.\ 0.959), showing that jointly evolving the harness and generator is more effective than optimizing them separately.

\paragraph{Evolution mechanisms.}
\label{sec:app-additional-ablations}
The last three rows remove one mechanism from the final ACT: failure exhibits in harness reflection, the non-target guard in Eq.~(\ref{eq:harness-admission}) (\emph{Target-only admission}), and the direction gate in Eq.~(\ref{eq:pair-admission}).
Removing failure exhibits weakens the Reflector's ability to diagnose actionable failures, with the largest drop in subject precision.
Target-only admission sharply reduces placement and separation, showing that optimizing a single failure mode without guarding other dimensions can damage text--scene coordination.
Removing the direction gate consistently degrades spatial metrics, indicating that unverified preference pairs provide a weaker training signal for generator adaptation.

\subsection{Human Study}

We conduct a blinded ACT--MiniMax H3 comparison with 10 volunteers on 30 randomly selected IVBench samples.
The two videos are shown synchronously with an animated reference describing the requested text, timing, and layout.
Sample order is randomized and display sides are balanced.
Participants choose ACT, H3, or ``About the same'' for information clarity, text placement, and overall visual quality.
Appendix~\ref{sec:app-human-study} provides the full setting.

Figure~\ref{fig:human-evolution}(a) shows that ACT receives more preferences on all three criteria.
The largest gaps appear in text placement (48.7\% vs.\ 25.0\%) and overall quality (50.3\% vs.\ 30.0\%).
Information clarity is closer (39.7\% vs.\ 31.3\%), with 29.0\% ties.
These results suggest that ACT improves perceived text placement and overall visual quality while maintaining comparable information clarity.
Appendix~\ref{sec:app-human-study} further reports human evaluations of evolution.

\subsection{Evolution Diagnostics}
Figure~\ref{fig:human-evolution}(b) visualizes the dual evolution processes.
Over 40 harness-search rounds, eight accepted updates reduce the harness diagnostic index (a normalized summary of the errors $e_j(h)$; lower is better) from 100 to 39.5.
Generator training loss decreases from 0.693 to 0.094 over the evolution process. Figure~\ref{fig:evolution-cases} compares Base ACT with evolved outputs at the same timestamps.
Both examples show that evolution improves text completeness and rendering consistency.
In the sunflower example, the truncated ``Sunflowe'' is rendered correctly as ``Sunflower,'' while the carrot example shows more complete and consistently placed captions across frames.

\section{Conclusion}

In this work, we introduced IVBench and ACT for informative video generation with coordinated text and visual content.
ACT follows a simple principle: plan text and scene together, render them separately, and use verification to both repair individual outputs and make the system self-evolving through dual evolution.
Our results show that text--scene coordination benefits from incorporating text requirements into scene planning before generation, while separate rendering provides precise control over text content and timing.
They also show that recurring execution feedback can improve both the harness and generator over time.
Together, IVBench and ACT provide a unified framework for evaluating and improving informative video generation under explicit text, timing, layout, and scene requirements.

\addtocontents{toc}{\protect\setcounter{tocdepth}{2}}
\clearpage
\begingroup
\renewcommand{\contentsname}{Appendix Contents}
\small
\hypersetup{hidelinks}
\tableofcontents
\endgroup

\appendix
\raggedbottom
\setcounter{topnumber}{5}\setcounter{bottomnumber}{3}\setcounter{totalnumber}{10}
\setcounter{dbltopnumber}{3}
\renewcommand{\topfraction}{0.95}\renewcommand{\bottomfraction}{0.95}
\renewcommand{\textfraction}{0.04}\renewcommand{\floatpagefraction}{0.70}
\renewcommand{\dbltopfraction}{0.95}\renewcommand{\dblfloatpagefraction}{0.70}
\setlength{\textfloatsep}{9pt plus 2pt minus 2pt}
\setlength{\dbltextfloatsep}{9pt plus 2pt minus 2pt}
\setlength{\floatsep}{7pt plus 2pt minus 2pt}
\setlength{\dblfloatsep}{7pt plus 2pt minus 2pt}
\setlength{\intextsep}{7pt plus 2pt minus 2pt}
\setlength{\abovedisplayskip}{7pt plus 2pt minus 2pt}
\setlength{\belowdisplayskip}{7pt plus 2pt minus 2pt}
\setlength{\abovedisplayshortskip}{3pt plus 1pt minus 1pt}
\setlength{\belowdisplayshortskip}{3pt plus 1pt minus 1pt}
\captionsetup{skip=4pt}
\makeatletter
\setlength{\@fptop}{0pt}\setlength{\@dblfptop}{0pt}
\setlength{\@fpsep}{8pt}\setlength{\@dblfpsep}{8pt}
\makeatother
\tcbset{actprompt/.append style={left=6pt,right=6pt,top=5pt,bottom=5pt,before skip=6pt,after skip=6pt}}
\section{More Details on IVBench}
\label{sec:sup-bench}

\subsection{Construction and Annotation}
\label{sec:sup-bench-const}

\paragraph{Authoring.}
Each IVBench sample is a generation request written from scratch by one of the authors, who designs a scene and specifies its description, required strings, display intervals on a five-second timeline, and qualitative layout instructions, optionally with a reference input.
Required strings are screen-aligned overlay text.
Text printed on objects, such as product packaging or book pages, is not part of the required strings, and scenes were designed to avoid such objects where possible.

\paragraph{Quality control.}
Each sample was reviewed by two reviewers with relevant industry backgrounds for content compliance, task usability, coherence, and appropriateness, and samples with identified problems were revised and rechecked.
GPT-5.6 Sol and Claude Opus 4.8 served as supplementary reviewers that flag potential issues, while final decisions were made by the human reviewers.
The LLM check covers content appropriateness, factual and logical correctness, consistency among fields, visual coherence, text content, timing, and placement, and returns PASS, REVISE AND RECHECK, or NEEDS VERIFICATION together with the affected fields.

\paragraph{Domain composition.}
IVBench contains 500 samples across five application domains, with 100 samples in each domain (Fig.~\ref{fig:composition}(a)). \textbf{Science} contains explanations (60) and facts (40); \textbf{Public Service} contains safety warnings (55) and environmental messages (45); \textbf{Tutorial} contains cooking (45), language (45), and fitness (10); \textbf{Advertisement} contains service (50) and subject advertisements (50); and \textbf{Documentary} contains nature (40), travel (20), history (20), and biography (20).

\paragraph{Sample format.}
Each sample is stored as a JSON file containing a scene description, required strings, display intervals, qualitative layout instructions, and an optional reference.
The dataset contains 1,403 text events, with two to four events per sample, defined over a five-second timeline.

\paragraph{Layouts and references.}
Regions are represented by normalized $(x,y,w,h)$ coordinates.
Generation receives only the corresponding qualitative spatial instruction. Numerical target regions are used only for evaluation.
The dataset includes 340 text-to-video, 110 subject-reference-to-video, 40 image-to-video, and 10 skeleton-to-video samples.

\paragraph{Reference sources and licenses.}
Reference images come from Wikimedia Commons, Pexels, author-created images, and online product images.
The 10 skeleton conditioning videos are derived from Pexels motion clips through pose extraction and skeleton rendering.
Assets from Wikimedia Commons and Pexels follow their original licenses, and author-created images will be released under CC BY 4.0.
Product images are used with permission from the rights holder for non-commercial research, and the released benchmark will carry the same non-commercial restriction.

\subsection{Metrics}
\label{sec:sup-bench-metrics}

\paragraph{Sampling and notation.}
We uniformly sample $F=16$ frames from each video and examine sensitivity to the temporal sampling density in Appendix~\ref{sec:temporal-sensitivity}.
Each sampled frame $f$ at timestamp $t_f$ represents a temporal cell $C_f$, whose boundaries are defined by the midpoints between neighboring sampled frames.
For each text event $e$, let $s_e$, $I_e$, and $R_e$ denote the required string, display interval, and target region, respectively.
Frames whose timestamps fall within $I_e$ are treated as active:
\begin{equation}
A_e=\{f:t_f\in I_e\}.
\end{equation}
Let $B_{ef}$ denote the matched OCR box for event $e$ in frame $f$, and let $S_f$ denote the detected subject box.
All spatial coordinates are normalized.

\paragraph{Text accuracy.}
OCR is applied to the full frame, and detections with confidence below $0.30$ are discarded.
Text matching applies Unicode NFC normalization, whitespace collapsing, and case folding while preserving punctuation.
For each event, the target string is compared against individual OCR spans and their reading-order concatenations.
Let $\mathcal{W}_f(s_e)$ denote the candidate strings considered by the matcher.
The frame-level accuracy is
\begin{equation}
\begin{gathered}
a_{ef}=\max_{u\in\mathcal{W}_f(s_e)}
\left[1-\frac{d_{\mathrm{Lev}}(s_e,u)}{|s_e|}\right]_+,
\\
Q_{\mathrm{text}}=\frac{1}{E}\sum_{e=1}^{E}
\frac{1}{|A_e|}\sum_{f\in A_e}a_{ef},
\end{gathered}
\label{eq:app-text}
\end{equation}
where $d_{\mathrm{Lev}}$ denotes the character-level edit distance and $E$ is the number of text events.
Missing detections receive a score of zero.
Whole-word matching allows extra surrounding words, but requires the target itself to appear as a complete word.

\paragraph{Placement.}
Placement measures the fraction of the matched text box that lies within the requested region:
\begin{equation}
Q_{\mathrm{place}}=\frac{1}{E}\sum_{e=1}^{E}
\frac{1}{|A_e|}\sum_{f\in A_e}
\frac{|B_{ef}\cap R_e|}{|B_{ef}|}.
\label{eq:app-place}
\end{equation}
Missing or zero-area boxes receive a score of zero.
The matched box $B_{ef}$ is the box of the best-matching OCR span, regardless of its text accuracy, so that placement measures position independently of recognition quality.
When the best match is the concatenation of multiple spans, $B_{ef}$ is the enclosing box of the spans whose own text accuracy is at least $0.34$, provided that adjacent rows are within $0.12$ of the frame height vertically; otherwise, we use the largest localized span in the frame.

\paragraph{Timing.}
A target string is considered present in frame $f$ when $a_{ef}\geq0.75$.
Its observed temporal support is
$O_e=\bigcup_{f:a_{ef}\geq0.75}C_f$,
which includes detections outside the requested interval.
The requested temporal support on the same sampling grid is
$G_e=\bigcup_{f\in A_e}C_f$.
Timing is measured using temporal IoU:
\begin{equation}
Q_{\mathrm{time}}=\frac{1}{E}\sum_{e=1}^{E}
\frac{|O_e\cap G_e|}{|O_e\cup G_e|}.
\label{eq:app-timing}
\end{equation}
If the target string is never detected, its timing score is zero.
Text appearing too early or too late enlarges the union and therefore lowers the score.

\paragraph{Subject IoU and precision.}
Let $R_{\mathrm{subj}}$ denote the requested subject region, and let $\Pi_a$ denote projection onto the constrained axis $a\in\{x,y\}$.
For each frame, we compute
\begin{equation}
\begin{gathered}
J_f=\frac{|\Pi_a(S_f)\cap\Pi_a(R_{\mathrm{subj}})|}
{|\Pi_a(S_f)\cup\Pi_a(R_{\mathrm{subj}})|},
\\
P_f=\frac{|\Pi_a(S_f)\cap\Pi_a(R_{\mathrm{subj}})|}
{|\Pi_a(S_f)|}.
\end{gathered}
\label{eq:app-subject}
\end{equation}
For targets constrained along both axes, we instead use two-dimensional intersection and union areas.
The sample-level scores are
$Q_{\mathrm{IoU}}=\operatorname{median}_f J_f$
and
$Q_{\mathrm{prec}}=\operatorname{median}_f P_f$.
IoU measures agreement in subject position and spatial extent, while precision measures the fraction of the detected subject that lies within the requested region.

\paragraph{Scene alignment.}
Each scene description is first decomposed by Gemini 2.5 Flash~\citep{comanici2025gemini} into three to eight visual claims covering entities, attributes, actions, and scene settings.
Claims related to text, timing, layout, or text--subject overlap are excluded.

Let $c_1,\ldots,c_M$ denote the claims for a sample and $b_m\in\{0,1\}$ the judge's support decision for claim $m$.
Scene alignment is computed as
\begin{equation}
Q_{\mathrm{scene}}=\frac{1}{M}\sum_{m=1}^{M}b_m.
\label{eq:app-scene}
\end{equation}
Gemini 2.5 Flash evaluates these claims at temperature zero using six uniformly sampled frames.
Before evaluation, detected text regions are pixelated so that the judge focuses on scene content rather than the rendered text.

\paragraph{Separation.}
Separation measures the spatial overlap between text and the main subject.
For each active event--frame pair with valid detections, let $B_{ef}$ denote the matched text box and $S_f$ the tight bounding box of the detected subject mask.
We compute the overlap relative to both regions:
\begin{equation}
r^{T}_{ef}=\frac{|B_{ef}\cap S_f|}{|B_{ef}|},
\qquad
r^{S}_{ef}=\frac{|B_{ef}\cap S_f|}{|S_f|}.
\end{equation}
The separation score is
\begin{equation}
Q_{\mathrm{sep}}
=
1-\max\!\left\{
\operatorname{p}_{95}(r^{T}),
\operatorname{p}_{95}(r^{S})
\right\}.
\label{eq:app-separation}
\end{equation}
The 95th percentile is computed over all valid event--frame pairs using linear interpolation.
Normalizing by both regions captures cases where the overlap is large relative to either the text or the subject.
If no valid text or subject box is available throughout the video, we set $Q_{\mathrm{sep}}=0$.

\paragraph{Evaluation implementation.}
We use PP-OCRv6 for text recognition~\citep{zhang2026pp}.
For subject detection, we use Grounding-DINO-base~\citep{liu2024grounding} followed by SAM 2.1 Hiera-large~\citep{ravi2025sam}, with both box and text thresholds set to $0.25$.
The resulting subject mask is converted to a tight axis-aligned bounding box for computing subject IoU, precision, and separation.
For frames with missed detections, we use the detected subject box with median area from the same clip.
If no subject is detected in any frame, subject IoU, precision, and separation are set to zero.
Scores are first aggregated within each sample and then averaged across samples.

\section{ACT Online Execution Details}

\label{sec:app-execution-details}

\subsection{Scene-Aware Compositing and Rendering}
\label{sec:app-sa}

\paragraph{Scene-aware compositing.}
The Planner analyzes sampled frames to estimate the subject location and identify clear, stable regions for text.
These observations, together with the planned text region and visual design guidance, guide the HTML overlay layout.
This adapts text placement when the generated scene deviates from the layout contract.

\paragraph{Rendering safeguards.}
The deterministic renderer fits text using measured element geometry and applies font-size, clipping, safe-area, and contrast checks.
When needed, it adjusts typography or adds a suitable background to preserve legibility.
All safeguards operate on the text overlay layer and leave the generated scene unchanged.

\subsection{Generation, Verification, and Repair Settings}
\label{sec:app-online-settings}

\paragraph{Inputs and budgets.}
Online execution takes a request $x$, a fixed harness $h$, and generator $p_\theta$.
For each request, ACT generates one initial scene, allows up to two layout repairs, and permits at most one scene regeneration.
We use a single scene candidate ($N=1$) for the evaluation.

\paragraph{Verification and acceptance.}
After text compositing, the Verifier evaluates the resulting video using programmatic text and geometry checks together with VLM-based visual inspection.
The resulting verification report contains a Boolean pass decision and an online score $s_{\mathrm{online}}\in[0,1]$ used only for execution-time acceptance and repair.

Before visual-audit constraints are applied, the online score is computed as
\begin{align}
s_{\mathrm{online}}
={}&
0.30\,q_{\mathrm{read}}
+0.18\,q_{\mathrm{contrast}}
+0.22\,q_{\mathrm{nonocc}}
\nonumber\\
&+
0.10\,q_{\mathrm{stable}}
+0.10\,q_{\mathrm{layout}}
+0.10\,q_{\mathrm{semantic}},
\label{eq:app-online-score}
\end{align}
where the terms measure text readability, visual contrast, subject non-occlusion, temporal stability, layout intrusiveness, and semantic support, respectively.
In the evaluated execution path, the semantic-support term takes its default value when it is not supplied to the programmatic scorer; semantic failures identified by the VLM audit are instead enforced through the rejection rules below.

Let $s_{\mathrm{final}}$ denote the final report score, obtained from $s_{\mathrm{online}}$ by setting it to zero when the required visual audit is incomplete and capping it at $0.40$ when a hard failure is detected.
An output is accepted only if a verification report is produced, the audit is complete, no hard failure is present, and
\begin{equation}
s_{\mathrm{final}}\geq \gamma,
\qquad \gamma=0.75.
\label{eq:app-online-acceptance}
\end{equation}
Otherwise, repairable failures are routed to repair, while other failures end execution and are recorded as explicit failures.
Table~\ref{tab:app-online-gates} summarizes the main rejection conditions.
These online verification signals are used only to control generation and repair and are separate from the IVBench evaluation metrics.

\begin{table}[!htbp]
\centering
\small
\renewcommand{\arraystretch}{1.08}
\caption{\textbf{Online verification settings.}
Main rejection conditions used during online execution and repair.}
\label{tab:app-online-gates}
\begin{tabular}{@{}>{\raggedright\arraybackslash}p{0.33\linewidth}>{\raggedright\arraybackslash}p{0.615\linewidth}@{}}
\toprule
Check & Condition for rejection \\
\midrule

Text and geometry &
High-priority text OCR $<0.75$; text--subject overlap normalized by text area $>0.15$; co-visible text-box IoU $>0.15$; panel area $>0.30$ of the frame; or clipped/out-of-frame text.
\\

Scene and semantics &
Unwanted in-video text, no usable safe region, black or empty footage, missing required scene content, or required VLM judgment $<0.50$.
\\

Audit validity &
Missing required checks, inconsistent judgments, or an incomplete visual audit.
\\

Optional region check &
Text containment in the planned region $<0.80$ when this check is enabled.
\\

\bottomrule
\end{tabular}
\end{table}

\paragraph{Repair routing.}
Failed outputs are routed according to the diagnosed failure.
Layout failures trigger overlay refinement while keeping the generated scene fixed.
Scene-content failures trigger prompt revision and scene regeneration when the regeneration budget permits.
Contract-level failures trigger contract revision followed by regeneration.
Each repaired output is verified again until it passes or the corresponding repair budget is exhausted.

\subsection{Online Execution Algorithm}
\label{sec:app-online-algorithm}

Algorithm~\ref{alg:act-online} summarizes the complete online workflow.

\paragraph{Stopping and retention.}
Layout repair keeps the generated scene fixed and updates only the text overlay.
Prompt and contract repairs consume the shared regeneration budget.
After each repair, the output is rendered and verified again.
Execution stops when the output passes verification or the corresponding repair budget is exhausted.
Generation, rendering, and verification errors are recorded as explicit failures.

\begin{algorithm}[!t]
\caption{ACT online execution}
\label{alg:act-online}
\fontsize{9}{10.5}\selectfont
\algrenewcommand{\algorithmicindent}{0.8em}
\begin{algorithmic}[1]
\Require Request $x$, fixed harness $h$, generator $p_\theta$; repair budgets $L,G,C$
\Ensure Output video $y$
\State $n_{\mathrm{lay}}, n_{\mathrm{gen}}, n_{\mathrm{con}} \gets 0,0,0$
\State $c \gets \textsc{Planner}(x)$
\State $v \sim p_\theta(\cdot\mid\pi(c),r)$
\State $o \gets \textsc{SceneAwareLayout}(v,c)$
\State $y \gets \textsc{Render}(v,o,\tau)$
\State $e \gets \textsc{Verifier}(y,x,c)$

\While{$e$ indicates a repairable failure}
    \State $d \gets \textsc{Route}(e)$

    \If{$d=\textsc{Layout}$}
        \If{$n_{\mathrm{lay}} \geq L$}
            \State \textbf{break}
        \EndIf
        \State $o \gets \textsc{Refiner}(o,v,c,e)$
        \State $y \gets \textsc{Render}(v,o,\tau)$
        \State $n_{\mathrm{lay}} \gets n_{\mathrm{lay}}+1$

    \ElsIf{$d=\textsc{Scene}$}
        \If{$n_{\mathrm{gen}} \geq G$}
            \State \textbf{break}
        \EndIf
        \State $\pi' \gets \textsc{Refiner}(\pi(c),c,e)$
        \State $v \sim p_\theta(\cdot\mid\pi',r)$
        \State $o \gets \textsc{SceneAwareLayout}(v,c)$
        \State $y \gets \textsc{Render}(v,o,\tau)$
        \State $n_{\mathrm{gen}} \gets n_{\mathrm{gen}}+1$

    \ElsIf{$d=\textsc{Contract}$}
        \If{$n_{\mathrm{con}} \geq C$ \textbf{or} $n_{\mathrm{gen}} \geq G$}
            \State \textbf{break}
        \EndIf
        \State $c' \gets \textsc{Refiner}(c,x,e)$
        \If{$c'=c$}
            \State \textbf{break}
        \EndIf
        \State $c \gets c'$
        \State $v \sim p_\theta(\cdot\mid\pi(c),r)$
        \State $o \gets \textsc{SceneAwareLayout}(v,c)$
        \State $y \gets \textsc{Render}(v,o,\tau)$
        \State $n_{\mathrm{con}} \gets n_{\mathrm{con}}+1$
        \State $n_{\mathrm{gen}} \gets n_{\mathrm{gen}}+1$

    \Else
        \State \textbf{break}
    \EndIf

    \State $e \gets \textsc{Verifier}(y,x,c)$
\EndWhile

\State \Return $y$
\end{algorithmic}
\end{algorithm}

Here, $L$, $G$, and $C$ denote the budgets for layout repair, scene regeneration, and contract revision, respectively.
We use $L=2$, $G=1$, and $C=1$ in evaluation.
Scene-prompt and contract repairs share the regeneration budget $G$, so at most one additional scene is generated after the initial sample.

\section{Verifier-Guided Dual Evolution Details}

\label{sec:app-dual-evolution-details}

\subsection{Evolution Loop}
\label{sec:sup-evolution-loop}

ACT evolves the harness and generator from the same stream of execution feedback.
For each production round, the current harness $h_t$ and generator $p_{\theta_t}$ process a batch of requests and produce execution records.
These records are used both to evolve the harness and to construct direction-verified preference pairs for generator adaptation.
The retained updates $(h_{t+1},\theta_{t+1})$ are then used for the next production round.
Either component may remain unchanged when no update satisfies its acceptance conditions.
Algorithm~\ref{alg:act-dual-evolution} summarizes this process. Here, $\textsc{DPOP}(\cdot,\theta_t;\theta_0)$ updates $\theta_t$ with the initial generator $p_{\theta_0}$ as the fixed reference.

\begin{algorithm}[!t]
\caption{Verifier-guided dual evolution of ACT}
\label{alg:act-dual-evolution}
\fontsize{9}{10.5}\selectfont
\algrenewcommand{\algorithmicindent}{0.8em}
\begin{algorithmic}[1]
\Require Request stream; initial harness $h_0$ and generator $p_{\theta_0}$;
update budget $T$; collection trigger $K$; minimum preference pairs $M$
\Ensure Evolved harness $h_T$ and generator $p_{\theta_T}$

\State $\mathcal{W}\gets\emptyset$
\Comment{Persistent pool of eligible passing scenes}

\For{$t=0,\ldots,T-1$}
    \State $\mathcal{R}_t \gets \textsc{ExecuteBatch}(h_t,\theta_t)$
    \Comment{Accumulate execution feedback}
    \State $(h_{t+1},\theta_{t+1})\gets(h_t,\theta_t)$

    \For{$i=1,2$}
    \Comment{Up to two harness proposals per round}
        \State $\tilde{h}\gets\textsc{EvolveHarness}(h_t,\mathcal{R}_t)$
        \If{$\tilde{h}$ satisfies the admission criteria}
            \State $h_{t+1}\gets\tilde{h}$
            \State \textbf{break}
        \EndIf
    \EndFor

    \State $\mathcal{W}\gets
    \mathcal{W}\cup\textsc{EligiblePassingScenes}(\mathcal{R}_t)$

    \If{$|\mathcal{W}|\geq K$}
        \State $\mathcal{D}_{\mathrm{pref}}
        \gets\textsc{BuildPreferencePairs}(\mathcal{W},\theta_t)$
        \If{$|\mathcal{D}_{\mathrm{pref}}|\geq M$}
            \State $\theta_{t+1}\gets
            \textsc{DPOP}(\mathcal{D}_{\mathrm{pref}},\theta_t;\theta_0)$
            \State $\mathcal{W}\gets\emptyset$
        \EndIf
    \EndIf
\EndFor

\State \Return $(h_T,\theta_T)$
\end{algorithmic}
\end{algorithm}

Execution records are accumulated as requests are processed.
Passing raw scenes are retained in the pool $\mathcal{W}$ until enough eligible samples are available for preference-pair construction and generator adaptation.

\subsection{Harness Evolution Details}
\label{sec:sup-agent-evolution}

The editable harness is $h=(P,R)$, where $P$ contains the Planner's contract-planning and text-layout strategies and $R$ contains the renderer's text presentation rules.
Harness evolution jointly searches these components while changing one component in each proposal.

\paragraph{Search data.}
Harness evolution uses execution records from the same batches used for generator evolution.
Within each batch, requests are split approximately $80/20$ into development and held-out subsets.
The development subset is used for failure diagnosis, proposal generation, and evaluation on stored videos, while preference pairs are collected from all requests in the batch.
For generation-planner updates that pass this initial evaluation, a small portion of the held-out subset is used for regeneration-based validation.
During regeneration-based validation, the generator state, reference input, random seed, and sampling settings are kept identical between the current and candidate planners.

\paragraph{Diagnostics and failure evidence.}
For development subset $\mathcal D$, the lower-is-better diagnostic indicator is
\begin{equation}
\mathbf e(h;\mathcal D)
=
\left(
\mathbf e_R,
\mathbf e_{P_{\mathrm{layout}}},
\mathbf e_{P_{\mathrm{contract}}}
\right),
\end{equation}
where
\begin{align}
\mathbf e_R
&=
(e_{\mathrm{leg}},e_{\mathrm{frame}},e_{\mathrm{safe}},
e_{\mathrm{coll}},e_{\mathrm{font}}), \\
\mathbf e_{P_{\mathrm{layout}}}
&=
(e_{\mathrm{occ}},e_{\mathrm{region}}), \\
\mathbf e_{P_{\mathrm{contract}}}
&=
(e_{\mathrm{clash}},e_{\mathrm{cap}},
e_{\mathrm{subj}},e_{\mathrm{busy}}).
\end{align}
The three groups measure renderer legibility and geometry, layout-level subject occlusion and region compliance, and contract-level subject--text conflicts, text-region capacity, subject placement, and region busyness, respectively.

The Reflector also receives concrete failure examples associated with these diagnostics.
These examples localize the observed failure and provide context for proposing a targeted planning or rendering update.

\paragraph{Admission details.}
Candidate updates are admitted according to Eq.~(\ref{eq:harness-admission}).
In addition to improving the targeted diagnostic and reducing the overall diagnostic error, an update must keep regressions on non-target diagnostics within predefined bounds and pass validity checks for execution, text preservation, and layout regions.
Specifically, the failure rate of any non-target diagnostic may increase by at most $0.25$.

\subsection{Generator Evolution Details}
\label{sec:sup-dpop}

\subsubsection{Direction-Verified Preference-Pair Settings}
\label{sec:sup-preference-pairs}

\begin{figure*}[!htbp]
\centering
\includegraphics[width=\linewidth]{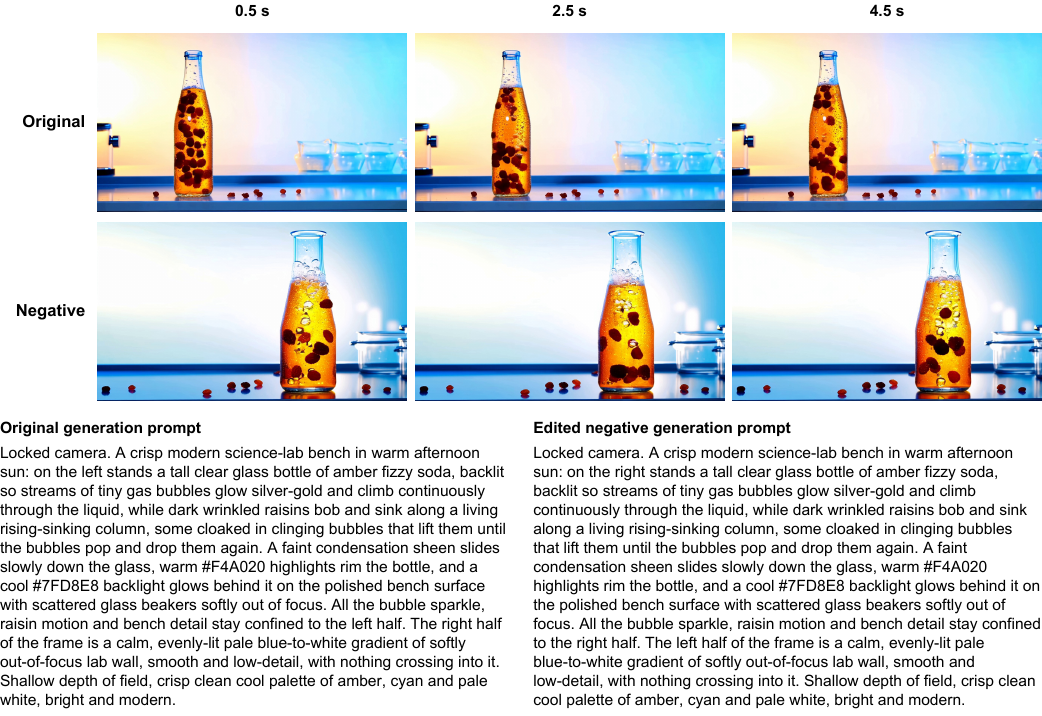}
\caption{\textbf{Subject-position example (bottle).}}
\label{fig:app-dpop-bottle-pair}
\end{figure*}

\begin{figure*}[!htbp]
\centering
\includegraphics[width=\linewidth]{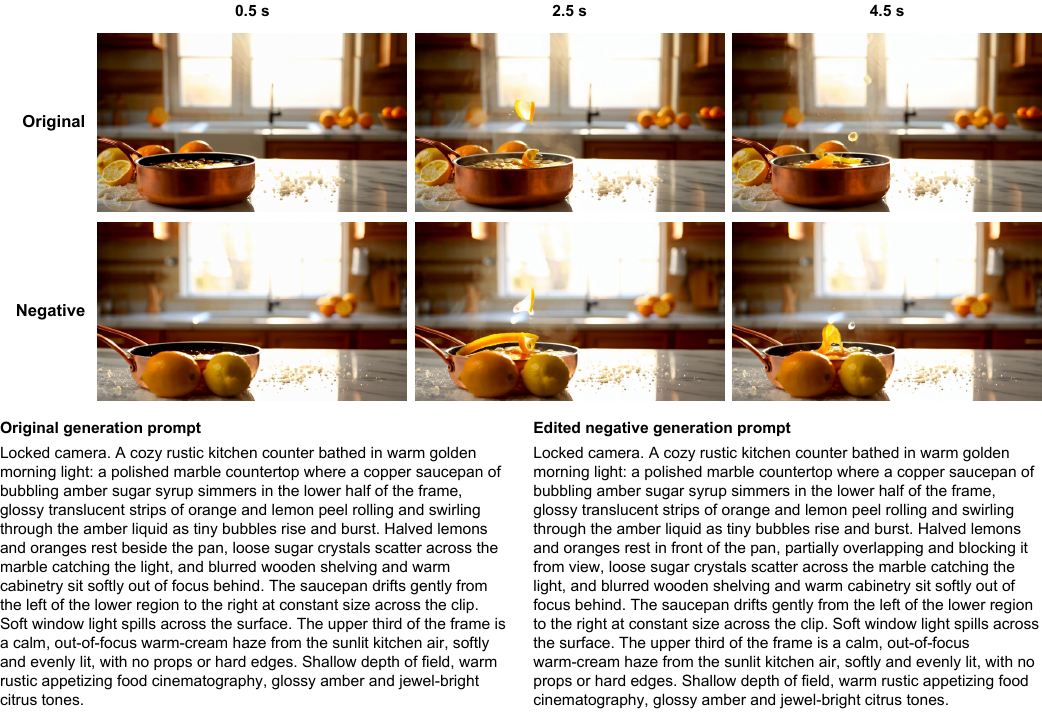}
\caption{\textbf{Occlusion example (citrus and pan).}}
\label{fig:app-dpop-citrus-pair}
\end{figure*}

Preference-pair construction follows Sec.~\ref{sec:m-generator-training}.
The preferred sample $v^+$ is the raw scene from a passing execution before text compositing.
The negative sample $v^-$ is generated using a targeted prompt edit while keeping the seed, generator, reference input, and sampling settings fixed.
Both $v^+$ and $v^-$ are conditioned on the original prompt $\pi(c)$ during preference training.
Figures~\ref{fig:app-dpop-bottle-pair} and~\ref{fig:app-dpop-citrus-pair} show two example pairs, with negative prompts proposed by the Reflector.
All pairs are generated with the same Wan2.1-VACE-1.3B model at 81 frames, 16 fps, and $832\times480$ resolution.

For direction verification, $q_k$ measures the contract-related spatial property targeted by the prompt edit, such as subject placement, subject visibility, or clearance of the reserved text region, with higher values indicating better performance.
Pairs are admitted according to Eq.~(\ref{eq:pair-admission}) with $m_k=0.02$.

\subsubsection{Diffusion DPOP}
\label{sec:sup-diffusion-dpop}

\paragraph{Flow-matching score.}
Wan2.1-VACE~\citep{vace} predicts velocity~\citep{lipman2022flow}.
For a clean video latent $z_0^\pm$, we sample Gaussian noise $\epsilon$ and a timestep with noise level $u_t$:
\begin{equation}
z_t^\pm
=
(1-u_t)z_0^\pm+u_t\epsilon,
\qquad
v_*^\pm
=
\epsilon-z_0^\pm.
\label{eq:app-flow-path}
\end{equation}
The preferred and rejected videos share the same timestep and noise realization.

For conditioning $a=(\pi(c),r)$, let
\begin{equation}
\begin{gathered}
e_\theta^\pm
=
w_t\frac{1}{N}
\left\|
v_\theta(z_t^\pm,t,a)-v_*^\pm
\right\|_2^2,
\\
\Delta_\pm
=
e_\theta^\pm-e_{\mathrm{ref}}^\pm,
\end{gathered}
\label{eq:app-flow-errors}
\end{equation}
where $N$ is the number of scored latent elements, $w_t$ is the scheduler-dependent training weight, and $e_{\mathrm{ref}}^\pm$ is the same error computed with the reference $p_{\mathrm{ref}}$, a frozen copy of the initial generator $p_{\theta_0}$.

\paragraph{Objective.}
We approximate the log-ratio score in Eq.~(\ref{eq:dpop}) using
$\hat{s}_\theta^\pm=-\Delta_\pm/2$.
The resulting objective is
\begin{equation}
\mathcal{L}_{\mathrm{DPOP}}
=
\mathbb{E}
\left[
\operatorname{softplus}
\left(
\frac{\beta}{2}
\left\{
\Delta_+-\Delta_-
+
\lambda[\Delta_+]_+
\right\}
\right)
\right].
\label{eq:app-flow-dpop}
\end{equation}
The first two terms favor the preferred video over the negative, while the final term penalizes deterioration of the preferred sample relative to the frozen reference.
Setting $\lambda=0$ recovers the corresponding flow-DPO objective~\citep{liu2026improving}.

The reference is fixed to the initial generator $p_{\theta_0}$ for all training runs and is never updated, while LoRA updates are applied only to the policy generator.
Training hyperparameters are provided in Appendix~\ref{sec:app-repro-config}.

\section{Experimental Settings}

\label{sec:app-experimental-settings}

\subsection{ACT Configuration}
\label{sec:app-repro-config}

All experiments run on a server with eight NVIDIA H200 GPUs.
Tables~\ref{tab:app-runtime-config} and~\ref{tab:app-training-config} summarize the generation, evolution, and generator-adaptation settings.

\begin{table}[!htbp]
\centering
\small
\renewcommand{\arraystretch}{1.08}
\caption{\textbf{Generation and evolution settings.}}
\label{tab:app-runtime-config}
\begin{tabular}{@{}>{\raggedright\arraybackslash}p{0.37\linewidth}>{\raggedright\arraybackslash}p{0.575\linewidth}@{}}
\toprule
Parameter & Setting \\
\midrule
\multicolumn{2}{@{}l}{\emph{Generation and online execution}}\\
Generator / agent model & Wan2.1-VACE-1.3B / Claude Opus 4.8 \\
Online text verification & EasyOCR (online verification and repair) \\
Benchmark OCR & PP-OCRv6 (IVBench evaluation) \\
Video format & $832\times480$; 81 frames; 16 fps \\
Sampling & 50 steps; guidance 5.0; shift 5.0; context scale 1.0 \\
Candidate and repair budget & One initial scene; up to two layout repairs; $\le$ one scene regeneration \\
\midrule
\multicolumn{2}{@{}l}{\emph{Evolution and preference collection}}\\
Production batch & 64 samples per round \\
Harness search & 40 rounds; up to two proposals per round \\
Search split & Development/held-out: 80/20 \\
Negative sampling & Same as positive: 50 steps; guidance 5.0; shift 5.0; context scale 1.0 \\
Negative prompt edits & Up to three attempts \\
Training triggers & 64 admitted pairs \\
\bottomrule
\end{tabular}
\end{table}

\begin{table}[!htbp]
\centering
\small
\renewcommand{\arraystretch}{1.08}
\caption{\textbf{Generator-adaptation settings.}}
\label{tab:app-training-config}
\begin{tabular}{@{}>{\raggedright\arraybackslash}p{0.37\linewidth}>{\raggedright\arraybackslash}p{0.575\linewidth}@{}}
\toprule
Parameter & Setting \\
\midrule
Training hardware & Four NVIDIA H200 GPUs \\
Training video format & $832\times480$; 81 frames \\
Optimizer & AdamW; constant learning rate $10^{-5}$; weight decay 0.01 \\
LoRA & Rank 64; scaling parameter 128 \\
Adapted modules & Attention query, key, value, and output projections in the video transformer and VACE branch \\
DPOP coefficients & $\beta=600$; $\lambda=0.1$ \\
Batch size & One pair per GPU; 16 accumulation steps; global batch 64 \\
Total optimization steps & 80 \\
Gradient clipping & Maximum norm 1.0 \\
Gradient checkpointing & Enabled \\
\bottomrule
\end{tabular}
\end{table}

\subsection{Evaluation Protocol}
\label{sec:app-evaluation-protocol}

All methods in the main comparison are evaluated on the full 500-item IVBench, while ablations and model-sensitivity studies use a fixed 200-item subset selected by stratified sampling across subtasks.
Methods receive the same requested scene content, required text and timing, qualitative layout instructions, and available reference inputs, while numerical target regions are used only for evaluation.
Different generators support different conditioning interfaces and native formats, and their specific settings and inference budgets are summarized below.
Harness and generator evolution use a separate pool of about 3,000 requests, written with LLM assistance in the IVBench request format and covering all five domains. None of them matches an IVBench sample in normalized scene description, caption text, or generation prompt.
Each metric is first computed within a sample and then averaged across samples. Detailed metric definitions are provided in Appendix~\ref{sec:sup-bench}.

\subsection{Baseline Implementations}
\label{sec:app-baseline-settings}

Tables~\ref{tab:baseline-native-config} and~\ref{tab:baseline-adapted-config} summarize the conditioning interfaces, generation settings, and inference budgets of all baselines.
T2V, I2V, and R2V denote text-to-video, first-frame image-to-video, and subject-reference-to-video generation, respectively, while Skeleton2V uses a reference skeleton video for motion conditioning.
When a method does not support the required reference input, we use its T2V interface with the same textual request.
Numerical evaluation regions are never provided to the generators.
For methods with shorter native durations, outputs are temporally resampled to the five-second timeline before text compositing and evaluation.

\begin{table*}[!htbp]
\centering
\caption{\textbf{Native-generator configurations.}}
\label{tab:baseline-native-config}
\small
\renewcommand{\arraystretch}{1.08}
\begin{tabular}{@{}>{\raggedright\arraybackslash}p{.175\linewidth}>{\raggedright\arraybackslash}p{.257\linewidth}>{\raggedright\arraybackslash}p{.199\linewidth}>{\raggedright\arraybackslash}p{.296\linewidth}@{}}
\toprule
\textbf{Method} & \textbf{Reference / skeleton input} & \textbf{Output setting} & \textbf{Sampler / inference setting} \\
\midrule
\multicolumn{4}{@{}l}{\emph{Commercial generators}}\\
Gemini Omni & I2V/R2V images; Skeleton2V via video reference & 720p, 16:9; 5\,s & gemini-omni-flash-preview \\
Kling 3.0 & I2V first frame / R2V subject image; Skeleton2V via Omni video reference & 720p, 16:9, 5\,s & 3.0 for T2V/I2V; Omni for image/video reference; one shot; audio off \\
Seedance 2.0 & I2V/R2V images; Skeleton2V via video reference & 480p, 16:9, 5\,s & seedance-2.0; audio off \\
Wan-3.0 & I2V/R2V images; Skeleton2V via video reference & 480p, 16:9, 5\,s & wan3.0-video; prompt extension off \\
\addlinespace[3pt]
\multicolumn{4}{@{}l}{\emph{Open-weight generators}}\\
SANA-Video 2B & R2V as first frame; Skeleton2V: T2V adaptation & $832\!\times\!480$; 81 frames at 16 fps & 50 steps; CFG 6 \\
Wan2.1-VACE-1.3B & I2V/R2V images; Skeleton2V via pose-video control & $832\!\times\!480$; 81 frames at 16 fps & 50 steps; CFG 5; shift 5; context scale 1 \\
LongCat-Video & I2V / R2V as first frame; Skeleton2V: T2V adaptation & $832\!\times\!480$; 81 frames at 16 fps & 25 steps; CFG 4 \\
CogVideoX1.5-5B & I2V / R2V as first frame; Skeleton2V: T2V adaptation & $832\!\times\!480$; 81 frames at 16 fps & 50 steps; CFG 6 \\
LTX-Video-2.3 & I2V/R2V at frame 0; Skeleton2V via pose IC-LoRA & $832\!\times\!480$; 121 frames at 24 fps & 50 steps; CFG 3; STG 1 (block 28); modality guidance 3; rescale 0.7 \\
HunyuanVideo-1.5 & I2V / R2V as first frame; Skeleton2V: T2V adaptation & $832\!\times\!480$ T2V; $816\!\times\!480$ conditioned; 121 frames at 24 fps & 50 steps; checkpoint-default guider; no super-resolution stage \\
Wan2.2-14B & VACE-Fun-A14B; I2V/R2V; Skeleton2V via pose control & $832\!\times\!480$; 81 frames at 16 fps & 50 steps; CFG 5; shift 12; context scale 1 \\
MiniMax H3 & I2V/R2V images; Skeleton2V via Ref2VA video reference & $832\!\times\!480$; 124 frames at 24 fps & 50 sigma points (49 denoiser evaluations); guidance-distilled \\
\bottomrule
\end{tabular}
\end{table*}

\begin{table*}[!htbp]
\centering
\caption{\textbf{Structured, editing, and pipeline baselines.}}
\label{tab:baseline-adapted-config}
\small
\renewcommand{\arraystretch}{1.08}
\begin{tabular}{@{}>{\raggedright\arraybackslash}p{.159\linewidth}>{\raggedright\arraybackslash}p{.287\linewidth}>{\raggedright\arraybackslash}p{.505\linewidth}@{}}
\toprule
\textbf{Method} & \textbf{Backbone and conditioning} & \textbf{Generation / optimization / output selection} \\
\midrule
LVD & ZeroScope v2 576w; scene text; Skeleton2V: T2V adaptation & One sample; 40 steps, CFG 9; up to 5 latent-guidance updates per step for the first 10 steps. Native $576\times320$, 24 frames (about 8.33 fps). No candidate reranking. \\
GenMAC & VideoCrafter2; scene text; Skeleton2V: T2V adaptation & Up to 5 design--generate--verify/redesign rounds, one sample per round; 50 DDIM steps, CFG 12, $\eta=1$. $1024\times576$, 16 frames at 10 fps; retain the terminal round. \\
TTOM & Wan2.1-T2V-1.3B / VACE-1.3B; I2V/R2V and Skeleton2V pose control through VACE
& One 50-step video, CFG 5, shift 5. Rank-32 LoRA with AdamW at $10^{-3}$; up to 8 updates at each of the first 5 denoising steps with early stopping. $832\times480$, 81 frames at 16 fps. \\
EvoSearch & Wan2.1-T2V-1.3B / VACE-1.3B; I2V/R2V and Skeleton2V pose control through VACE
& 50-step DPM++ sampler, CFG 5; populations $(4,2,2)$ with evolution at steps $(15,30)$, one elite, and mutation 0.2. Eight decoded candidates are scored by VideoReward, and the highest-scoring one is retained. $832\times480$, 81 frames at 16 fps. \\
ViTeX-Edit-14B & VACE-1.3B source generator with Skeleton2V pose control; VACE-14B glyph editor
& One 50-step source generation followed by one 50-step edit per caption track, CFG 5. Editing uses $1280\times720$, 121 frames at 24 fps; the result is composited and returned at $832\times480$, 81 frames at 16 fps. No candidate reranking. \\
\midrule
End-to-end & Vanilla VACE-1.3B; Skeleton2V via pose control & One native generation; no ACT text compositor or repair. \\
Request-aware overlay & Vanilla VACE-1.3B; Skeleton2V via pose control & One generation without text-space reservation; request-aware overlay; no scene-aware placement or repair. \\
Best-of-$N$ & Vanilla VACE-1.3B; text-free request prompt; Skeleton2V via pose control
& $N=4$ seeds; request-aware overlay on each; select the highest online-verifier score. No planning, layout repair, or regeneration. \\
\rowcolor{actTableHighlight}
ACT & Wan2.1-VACE-1.3B; I2V/R2V images; Skeleton2V via pose control & One initial 50-step scene, CFG 5, shift 5; up to two layout repairs; at most one additional scene regeneration. \\
\bottomrule
\end{tabular}
\end{table*}

\paragraph{Shared request-aware overlay.}
LVD, GenMAC, TTOM, EvoSearch, Request-aware overlay, Best-of-$N$, and \emph{w/o Repair \& SA} use the same frozen text overlay.
It renders the requested strings at their specified intervals and qualitative locations without inspecting the generated scene or accessing evaluation-only regions.

\subsection{Ablation Study Settings}
\label{sec:app-ablation-settings}

\paragraph{Pipeline baselines.}
All pipeline baselines use vanilla VACE-1.3B.
\emph{End-to-end} directly generates the scene and text.
\emph{Request-aware overlay} adds the requested text after generation without text-space reservation, scene-aware compositing, or repair.
\emph{Best-of-$N$} uses the same text-free generation prompt as \emph{Request-aware overlay}, without contract planning.
It samples $N=4$ candidates with different seeds, applies the request-aware overlay to each, and selects the composite with the highest online-verifier score, checking subject placement against the qualitative layout instruction in the request.
It uses twice ACT's maximum scene-generation budget.

\paragraph{Component and evolution variants.}
Base ACT uses the original harness and vanilla generator with up to two layout repairs and one scene regeneration.
The component-removal variants in Table~\ref{tab:ablation-system}(b) disable repair, and \emph{w/o Repair \& SA} replaces SA with the request-aware overlay.
\emph{w/o Repair \& Contract} removes pre-generation contract planning, which disables text-space reservation and subject-layout guidance while retaining scene-aware compositing and the renderer.
The harness-only and generator-only variants update the indicated component while keeping the other fixed.
The three mechanism ablations in Table~\ref{tab:ablation-system}(c) retain the same online repair budget as final ACT and remove only the stated evolution mechanism.

\section{Additional Experimental Results}

\label{sec:app-additional-results}

\subsection{Evolution Diagnostics}
\label{sec:sup-evolution-diagnostics}
\label{sec:evolution-diagnostics}

\begin{figure*}[!htbp]
  \centering
  \includegraphics[width=\linewidth]{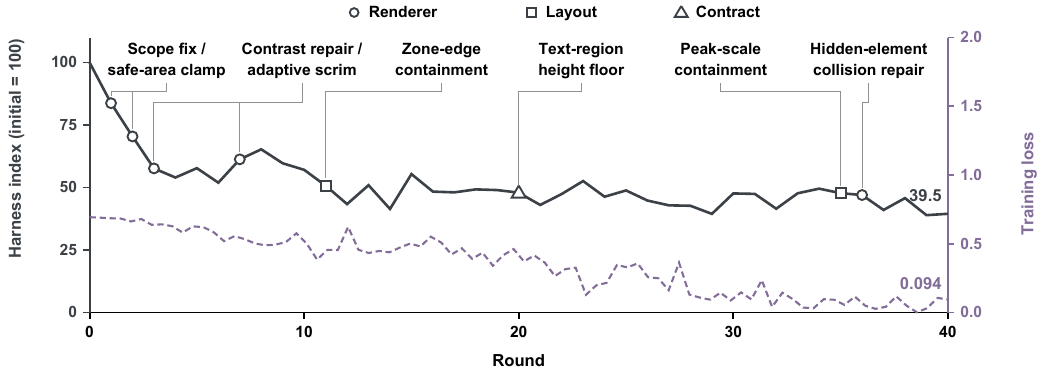}
  \caption{\textbf{Evolution diagnostics.}
Harness diagnostic index and generator training loss over 40 evolution rounds.
Markers denote accepted harness updates.}
  \label{fig:evolution-diagnostics}
\end{figure*}

Figure~\ref{fig:evolution-diagnostics} tracks the two evolution paths.
For harness evolution, let $d_{t,j}$ denote the normalized error of diagnostic $j$ after round $t$.
We report the index
\begin{equation}
I_t = 100\frac{\bar d_t}{\bar d_0},
\qquad
\bar d_t=\frac{1}{11}\sum_{j=1}^{11} d_{t,j},
\end{equation}
which averages the 11 diagnostics defined in Appendix~\ref{sec:sup-agent-evolution}.
The index is computed on rotating development subsets.

Over 40 search rounds, eight harness updates are accepted and the index decreases from 100 to 39.5, corresponding to a 60.5\% reduction in the diagnostic mean.
In parallel, generator training loss decreases from 0.693 to 0.094.
These traces show the optimization progress of harness and generator evolution. Representative harness updates include safe-area and contrast improvements in rendering, zone-edge containment in text layout, and a height floor for reserved text space in planning.
Later updates further address peak-scale containment and hidden-element collisions.

\begin{table*}[!htbp]
\centering
\renewcommand{\arraystretch}{1.08}
\caption{\textbf{Agent LLM sensitivity study.} }
\label{tab:app-model-sensitivity}
\small
\begin{tabular}{@{}lccccccc@{}}
\toprule
\multirow{2}{*}{\textbf{Model}}
 & \multicolumn{3}{c}{\textbf{Text}}
 & \multicolumn{3}{c}{\textbf{Scene}} & \textbf{Coordination} \\
\cmidrule(lr){2-4}\cmidrule(lr){5-7}\cmidrule(l){8-8}
 & Accuracy & Placement & Timing & IoU & Precision & Alignment & Separation \\
\midrule
Opus~4.8 & 0.961 & 0.981 & 0.931 & 0.614 & 0.955 & 0.781 & 0.916 \\
Opus~4.6 & 0.964 & 0.968 & 0.923 & 0.575 & 0.940 & 0.789 & 0.920 \\
GPT-5.6~Sol & 0.953 & 0.983 & 0.926 & 0.565 & 0.933 & 0.777 & 0.922 \\
Qwen3-VL-235B & 0.941 & 0.935 & 0.920 & 0.593 & 0.931 & 0.768 & 0.864 \\
\bottomrule
\end{tabular}
\end{table*}

\subsection{Commercial-Backbone Study}
\label{sec:commercial-kling-controls}

\paragraph{Settings.}
We evaluate four variants on a fixed 100-sample subset drawn from the full 500-item IVBench by stratified sampling, all using Kling as the frozen video generator with one scene candidate and no repair.
\begin{enumerate}
    \item \emph{Native Kling} receives the complete request and directly generates both the scene and on-screen text.
    \item \emph{Request-aware overlay} removes text from the generation prompt, generates a text-free scene, and adds the requested strings afterward at the specified times and qualitative locations.
    \item \emph{Contract guidance} further incorporates ACT's layout contract into scene generation, encouraging the subject to follow its planned region and leave the requested text area clear, while using the same overlay as the \emph{Request-aware overlay}.
    \item \emph{ACT} uses the same raw scenes as \emph{Contract guidance}, but replaces the request-aware overlay with scene-aware compositing and deterministic rendering from the final harness.
\end{enumerate}

\begin{table*}[!htbp]
\centering
\caption{\textbf{Kling commercial-backbone controls.} Higher is better and best scores are bold. B/C share the request-aware overlay; C/D share the generated scene.}
\label{tab:commercial-kling-controls}
\renewcommand{\arraystretch}{1.08}
\small
\begin{tabular}{@{}lccccccc@{}}
\toprule
\multirow{2}{*}{\textbf{Variant}}
 & \multicolumn{3}{c}{\textbf{Text}}
 & \multicolumn{3}{c}{\textbf{Scene}} & \textbf{Coordination} \\
\cmidrule(lr){2-4}\cmidrule(lr){5-7}\cmidrule(l){8-8}
 & Accuracy & Placement & Timing & IoU & Precision & Alignment & Separation \\
\midrule
A: Native Kling & 0.544 & 0.888 & 0.184 & 0.621 & 0.835 & 0.874 & 0.699 \\
B: w/ Request-aware overlay & 0.905 & 0.910 & 0.893 & 0.602 & 0.794 & 0.878 & 0.585 \\
C: w/ Contract guidance & 0.916 & 0.902 & 0.916 & 0.628 & \textbf{0.839} & 0.899 & 0.715 \\
\rowcolor{actTableHighlight}
D: w/ ACT & \textbf{0.962} & \textbf{0.938} & \textbf{0.942} & \textbf{0.630} & \textbf{0.839} & \textbf{0.902} & \textbf{0.745} \\
\bottomrule
\end{tabular}
\end{table*}

\paragraph{Results.}
Request-aware overlay greatly improves text accuracy and timing over native Kling, but weakens text--scene separation, showing that accurate post-hoc rendering alone does not solve coordination.
Adding contract guidance improves subject IoU and separation, demonstrating the benefit of shaping scene composition before text rendering.
Using the same raw scenes, ACT further improves text placement and separation through scene-aware compositing and deterministic rendering.
Together, these results further show that ACT's planning and rendering harness could be transferred to a frozen commercial generator.

\subsection{Temporal Sampling Sensitivity}
\label{sec:temporal-sensitivity}

Our default timing evaluation uniformly samples $F=16$ frames from each five-second video.
To test sensitivity to the temporal sampling density, for each saved video, we re-extract $F\in\{16,32,64\}$ uniformly spaced frames, run the same PP-OCRv6 recognizer and text-match threshold, and recompute timing IoU for Kling~3.0, MiniMax H3, and ACT.
Table~\ref{tab:temporal-sensitivity} reports the mean per-video timing score.

\begin{table}[!htbp]
\centering
\caption{\textbf{Temporal sampling sensitivity.}}
\label{tab:temporal-sensitivity}
\renewcommand{\arraystretch}{1.08}
\small
\begin{tabular}{@{}lccc@{}}
\toprule
Method & $F=16$ & $F=32$ & $F=64$ \\
\midrule
Kling~3.0 & 0.177 & 0.170 & 0.170 \\
MiniMax H3 & 0.616 & 0.615 & 0.618 \\
ACT (Ours) & 0.933 & 0.958 & 0.951 \\
\bottomrule
\end{tabular}
\end{table}

The method ordering remains ACT (Ours) $>$ MiniMax H3 $>$ Kling~3.0 at all three sampling densities.
ACT varies by at most 0.025 across the three settings, while MiniMax H3 and Kling~3.0 vary by 0.003 and 0.007, respectively.
These results show that denser temporal sampling can slightly change the absolute timing scores, but does not affect the comparative conclusions, supporting $F=16$ as a reasonable default for evaluation.

\subsection{Visual Quality of Generated Scenes}
\label{sec:app-visual-quality}

IVBench does not provide reference videos, so distribution-based metrics such as FVD are not applicable.
We therefore evaluate raw scenes before text compositing with six no-reference VBench metrics~\citep{huang2024vbench} on 50 IVBench samples under the same generation settings.
Vanilla VACE-1.3B generates from the original scene description, while ACT generates from its contract prompt with either the original generator (\emph{ACT w/o adaptation}) or the adapted generator (\emph{Final ACT}).

\begin{table}[!htbp]
\centering
\small
\renewcommand{\arraystretch}{1.08}
\setlength{\tabcolsep}{4pt}
\caption{\textbf{VBench quality of raw scenes} before text compositing on 50 IVBench samples.}
\label{tab:app-vbench-quality}
\begin{tabular}{@{}lccc@{}}
\toprule
VBench metric & \shortstack{Vanilla\\VACE} & \shortstack{ACT w/o\\adaptation} & \shortstack{Final\\ACT} \\
\midrule
Subject consistency & 0.965 & 0.981 & 0.979 \\
Background consistency & 0.958 & 0.985 & 0.976 \\
Aesthetic quality & 0.519 & 0.590 & 0.575 \\
Imaging quality & 0.632 & 0.628 & 0.653 \\
Motion smoothness & 0.992 & 0.992 & 0.994 \\
Dynamic degree & 0.240 & 0.220 & 0.220 \\
\bottomrule
\end{tabular}
\end{table}

As shown in Table~\ref{tab:app-vbench-quality}, contract prompting improves subject consistency, background consistency, and aesthetic quality over vanilla VACE-1.3B, with a slightly lower dynamic degree (0.220 vs.\ 0.240).
Generator adaptation changes each metric by at most 0.025: imaging quality improves from 0.628 to 0.653, aesthetic quality and background consistency decrease slightly (0.590 to 0.575 and 0.985 to 0.976), and dynamic degree is unchanged.
Compared with vanilla VACE-1.3B, Final ACT is better on five of the six metrics, indicating that preference training does not noticeably change visual quality.

\subsection{Agent LLM Sensitivity}
\label{sec:app-model-sensitivity}

Table~\ref{tab:app-model-sensitivity} evaluates ACT with different LLMs across all agent calls on the same fixed 200-item IVBench subset.
Opus~4.8, Opus~4.6, and GPT-5.6~Sol achieve similar performance across most metrics, showing that ACT is not tied to a specific proprietary LLM.
Their differences are mainly reflected in spatial metrics, while text accuracy and timing remain stable.
Qwen3-VL-235B shows larger drops in placement and separation, indicating that a weaker agent primarily affects spatial planning and text--scene coordination.
Nevertheless, it remains competitive on text accuracy, timing, subject precision, and scene alignment.
These results suggest that ACT can also operate with an open-weight agent model, providing a practical option for reducing reliance on proprietary APIs and controlling inference cost.

\section{Cost Analysis}
\label{sec:app-cost}

\paragraph{Online execution cost.}
We report the per-request online execution cost.
The evaluated configuration generates one $832\times480$ scene with 81 frames using 50 diffusion steps, followed by at most two layout repairs and one video regeneration.
Table~\ref{tab:app-cost} summarizes the averaged statistical values.
The mean end-to-end latency is 246.2\,s, of which scene generation accounts for 102.5\,s on average.

\begin{table}[!htbp]
\centering
\small
\renewcommand{\arraystretch}{1.08}
\caption{\textbf{Online execution cost.} Statistics are computed on 500 samples.}
\label{tab:app-cost}
\begin{tabular}{@{}lrr@{}}
\toprule
Statistic & Mean $\pm$ SD & Median \\
\midrule
End-to-end request time (s) & $246.18 \pm 87.23$ & 227.19 \\
Scene-generation time (s) & $102.47 \pm 59.25$ & 81.83 \\
\bottomrule
\end{tabular}
\end{table}

\paragraph{Comparison with baselines.}
Table~\ref{tab:app-wallclock} compares the mean wall-clock time per request with representative baselines on the same hardware.
ACT is comparable to MiniMax H3 (246\,s vs.\ 234\,s), 1.6$\times$ slower than TTOM, and 2.5$\times$ faster than EvoSearch, while outperforming all three in text accuracy, placement, timing, and separation (Table~\ref{tab:main}).
Its time beyond scene generation is spent on agent calls, rendering, and verification.

\begin{table}[!htbp]
\centering
\small
\renewcommand{\arraystretch}{1.08}
\caption{\textbf{Wall-clock time per request.} All methods run on the same hardware.}
\label{tab:app-wallclock}
\begin{tabular}{@{}lr@{}}
\toprule
Method & Time (s) \\
\midrule
TTOM & 152.87 \\
MiniMax H3 & 233.80 \\
ACT (Ours) & 246.18 \\
EvoSearch & 608.24 \\
\bottomrule
\end{tabular}
\end{table}

\paragraph{Repair workload.}
Our evolution also reduces the amount of online correction required.
Under the same online budget, the mean number of repairs decreases from 1.48 to 0.15, while first-pass acceptance increases from 14.8\% to 74.2\% and final-pass acceptance from 37.2\% to 86.4\%.

\begin{table}[!htbp]
\centering
\small
\renewcommand{\arraystretch}{1.08}
\caption{\textbf{Repair workload before and after evolution.}}
\label{tab:app-repair-evolution}
\begin{tabular}{@{}lrrr@{}}
\toprule
System & \shortstack{Mean\\repairs} & \shortstack{First-pass\\(\%)} & \shortstack{Final-pass\\(\%)} \\
\midrule
Base ACT & 1.48 & 14.8 & 37.2 \\
Final ACT & 0.15 & 74.2 & 86.4 \\
\bottomrule
\end{tabular}
\end{table}

\paragraph{API cost.}
Using Claude Opus~4.8 for agent inference, ACT consumes an average of 40,211 input tokens and 8,078 output tokens per request, corresponding to an API cost of \$0.403.

\section{Human Study Details}

\label{sec:app-human-study}

\begin{figure*}[!htbp]
\centering
\includegraphics[width=\linewidth]{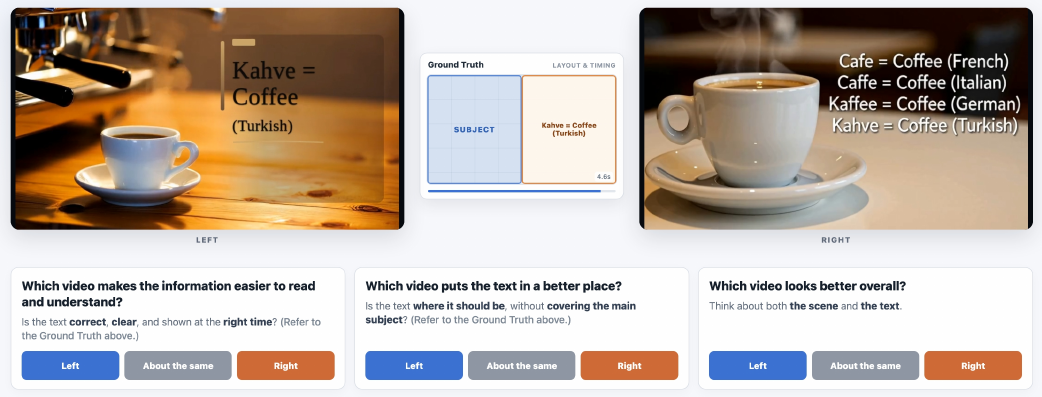}
\caption{\textbf{Human-study interface.}
Anonymous videos are shown with the text, timing, and layout reference and three preference questions.}
\label{fig:app-human-study-interface}
\end{figure*}

\paragraph{Participants and protocol.}
We randomly select 30 items from IVBench for matched ACT--MiniMax H3 comparisons.
Ten volunteers from different industries participate in the study.
Participation is voluntary, and no email or personal information is collected.
None of the human studies was submitted for IRB review, as they involve only anonymous ratings and preference judgments of generated videos and pose minimal risk.
All participants gave informed consent before taking part, were informed of the study's purpose, and could withdraw at any time.
Each trial compares the two methods on the same request and five-second timeline.
Method identities are hidden using Left/Right labels (Top/Bottom in portrait mode), with ACT shown on each side in 15 of the 30 trials.
Sample order is randomized.

\paragraph{Viewing interface.}
Participants view both muted videos alongside an animated reference showing the requested text, timing, and layout (Fig.~\ref{fig:app-human-study-interface}).
The reference serves as a guide to the request.
Both videos share synchronized playback, pause, and replay controls.

\paragraph{Questions.}
Each trial asks participants to compare the two videos on three criteria:
\begin{enumerate}
  \item \textbf{Information clarity:} ``Which video makes the information easier to read and understand?''
  Hint: ``Is the text correct, clear, and shown at the right time?''
  \item \textbf{Text placement:} ``Which video puts the text in a better place?''
  Hint: ``Is the text where it should be, without covering the main subject?''
  \item \textbf{Overall visual quality:} ``Which video looks better overall?''
  Hint: ``Think about both the scene and the text.''
\end{enumerate}
Each question allows either video or ``About the same'' as the response.
All three responses are required, and participants may replay or revisit trials before submission.

\begin{figure}[!htbp]\centering
\includegraphics[width=\linewidth]{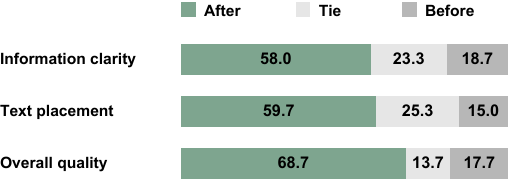}
\caption{\textbf{Human preference before and after evolution.} Response distributions for information clarity, text placement, and overall quality.}
\label{fig:app-human-evolution-preference}
\end{figure}

\paragraph{Evolution comparison.}
Another ten participants completed 30 random before/after video pairs with the same three questions.
Figure~\ref{fig:app-human-evolution-preference} shows a consistent preference for the after-evolution videos across all three criteria. For information clarity, 58.0\% of judgments prefer the after-evolution outputs, compared with 18.7\% for the before-evolution outputs. The gap is larger for text placement (59.7\% vs.\ 15.0\%) and overall quality (68.7\% vs.\ 17.7\%). Overall quality also has the lowest tie rate (13.7\%), compared with 23.3\% for information clarity and 25.3\% for text placement, indicating a more visible difference in the final presentation. These human results are also consistent with the automatic results in Table~\ref{tab:ablation-system}, where the evolved ACT achieves higher average IVBench scores than the pre-evolution system. Together, the automatic and human results show that evolution improves ACT at the system level, with the gains also being perceptible to human viewers.

\paragraph{Metric--human agreement.}
We fix 10 IVBench samples in advance, two from each domain, and collect videos from Wan2.1-VACE-1.3B, TTOM, MiniMax H3, Base ACT, and Final ACT, yielding 50 videos.
Three non-author raters independently score each video on seven dimensions corresponding to the IVBench metrics, using a 1--5 scale from ``almost entirely unmet'' to ``fully met.''
Videos are shown in random order with the task details and reference inputs, while method names, automatic scores, and verifier outputs are hidden.
Table~\ref{tab:app-metric-human} reports the Spearman correlation between each metric and the mean rating over the 50 videos.
All seven metrics correlate positively with human ratings.
Timing has the relatively lowest correlation, which may reflect differences between interval-based automatic scoring on sampled frames and holistic human judgments.

\begin{table}[!htbp]
\centering
\small
\renewcommand{\arraystretch}{1.08}
\setlength{\tabcolsep}{3.5pt}
\caption{\textbf{Agreement between IVBench metrics and human ratings.} Spearman correlation between each metric and the mean rating of three raters over 50 videos.}
\label{tab:app-metric-human}
\begin{tabular}{@{}ccccccc@{}}
\toprule
\multicolumn{3}{@{}c}{\textbf{Text}} & \multicolumn{3}{c}{\textbf{Scene}} & \multicolumn{1}{c@{}}{\textbf{Coord.}} \\
\cmidrule(r){1-3}\cmidrule(lr){4-6}\cmidrule(l){7-7}
Acc. & Place. & Time & IoU & Prec. & Align. & Sep. \\
\midrule
0.594 & 0.528 & 0.450 & 0.649 & 0.771 & 0.589 & 0.661 \\
\bottomrule
\end{tabular}
\end{table}

\section{Qualitative Comparisons}
\label{sec:app-evolution-cases}

\begin{figure*}[p]
\centering
\includegraphics[width=\linewidth]{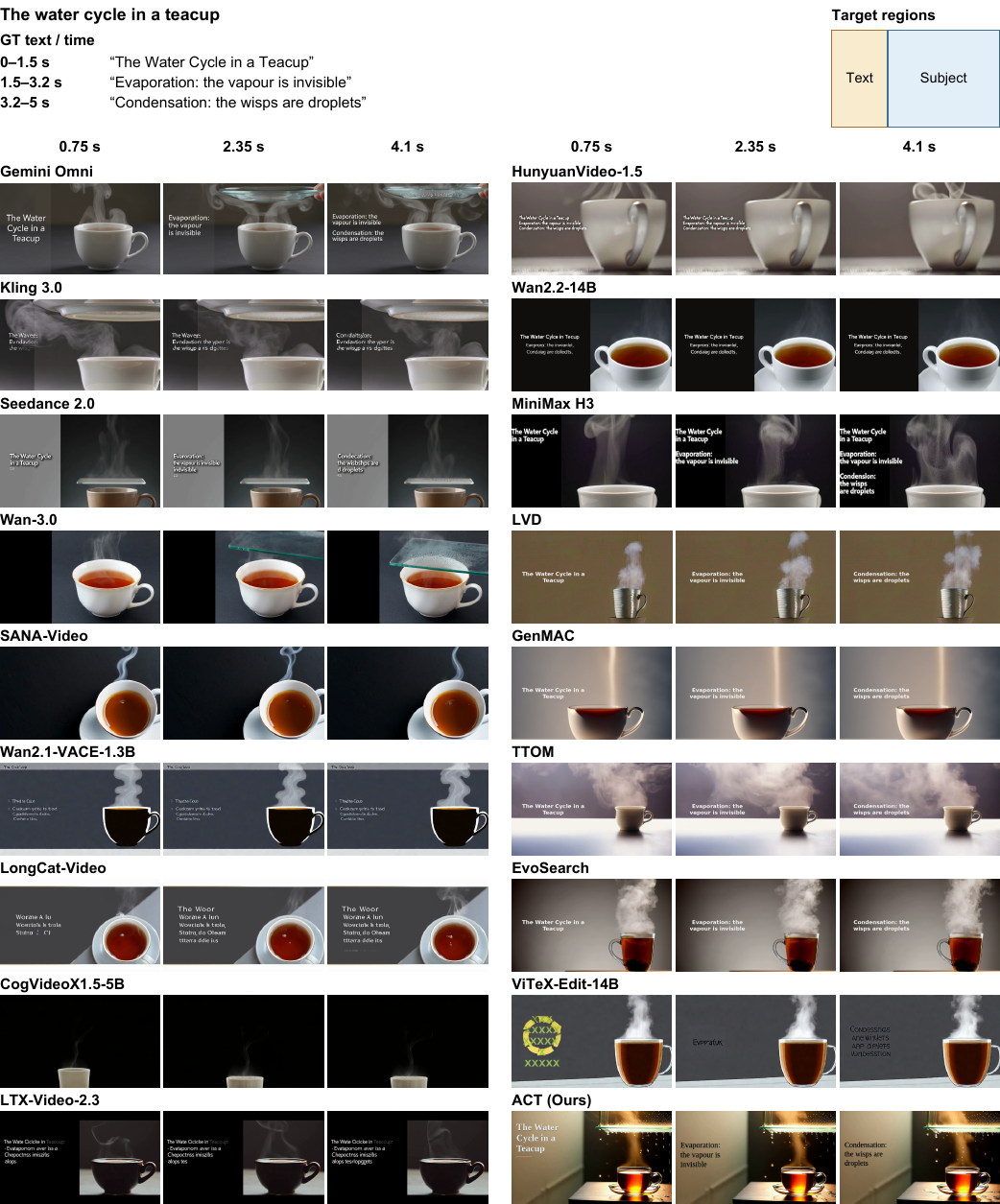}
\caption{\textbf{Temporal baseline comparison: The water cycle in a teacup.} All methods use the indicated timestamps. The requested text, display intervals, and target regions appear above the grid.}
\label{fig:baseline-temporal-teacup}
\end{figure*}

\begin{figure*}[p]
\centering
\includegraphics[width=\linewidth]{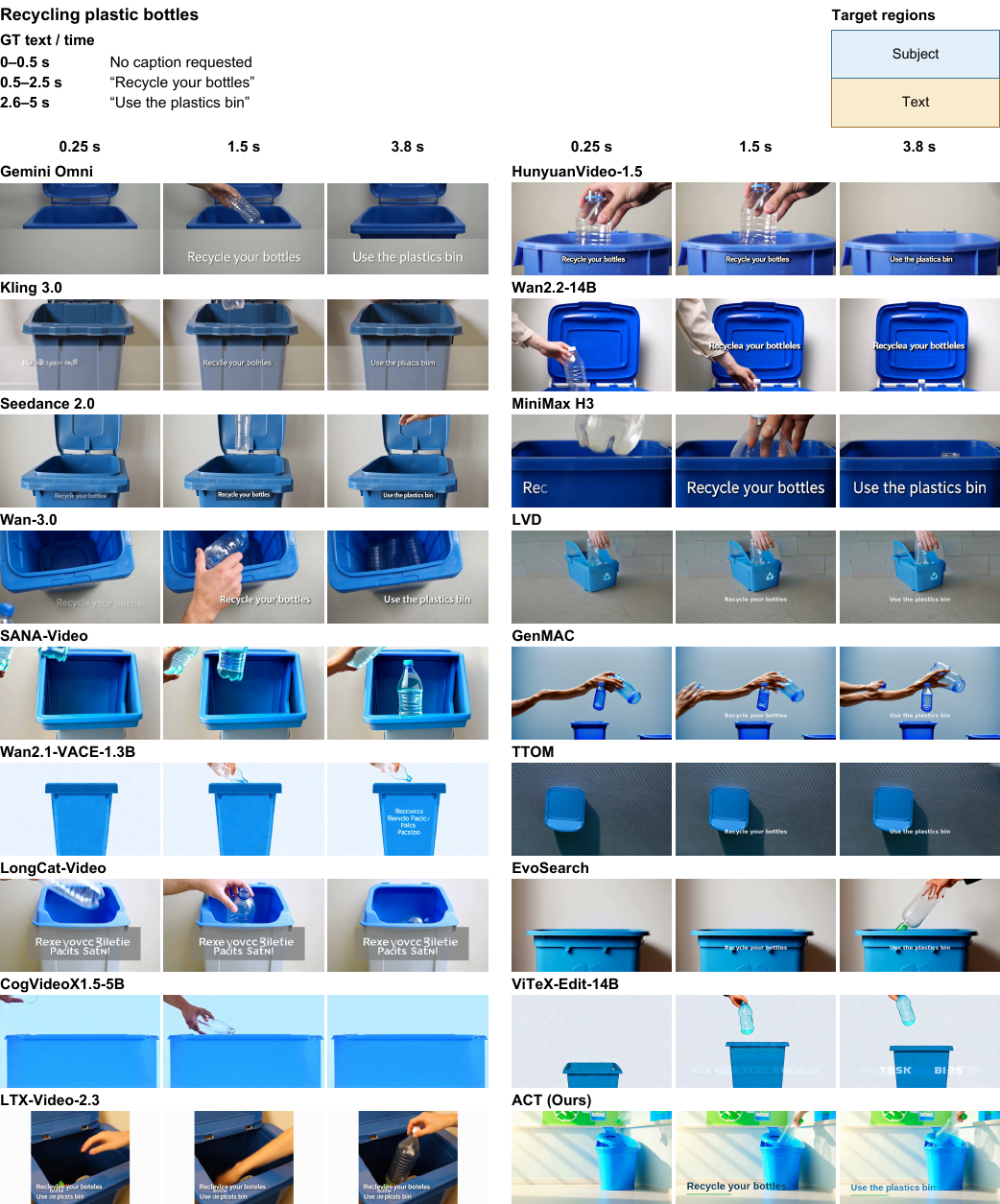}
\caption{\textbf{Temporal baseline comparison: Recycling plastic bottles.} All methods use the indicated timestamps. The requested text, display intervals, and target regions appear above the grid.}
\label{fig:baseline-temporal-env_protection_01}
\end{figure*}

\begin{figure*}[p]
\centering
\includegraphics[width=\linewidth]{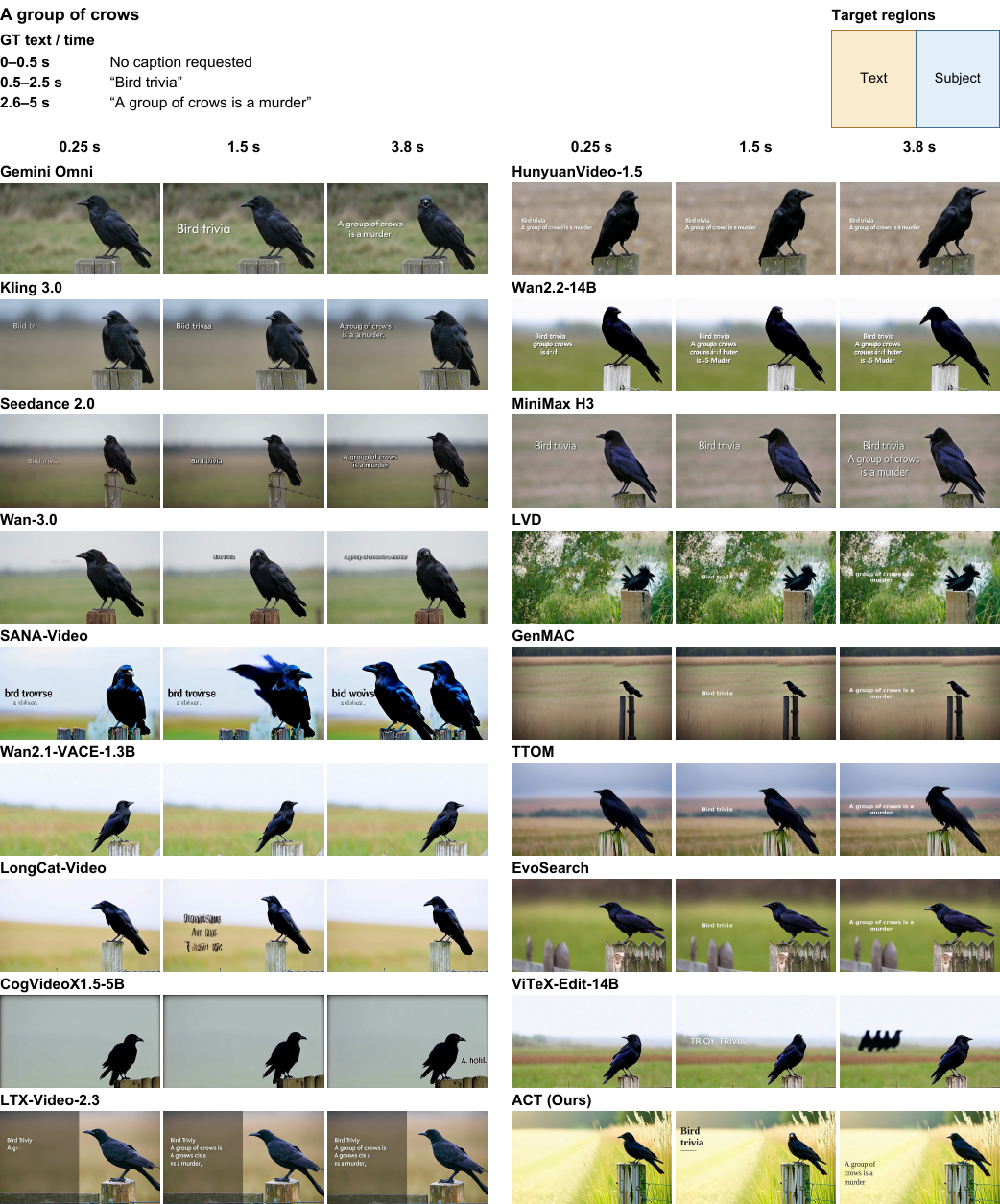}
\caption{\textbf{Temporal baseline comparison: A group of crows.} All methods use the indicated timestamps. The requested text, display intervals, and target regions appear above the grid.}
\label{fig:baseline-temporal-fun_facts_11}
\end{figure*}

\begin{figure*}[p]
\centering
\includegraphics[width=\linewidth]{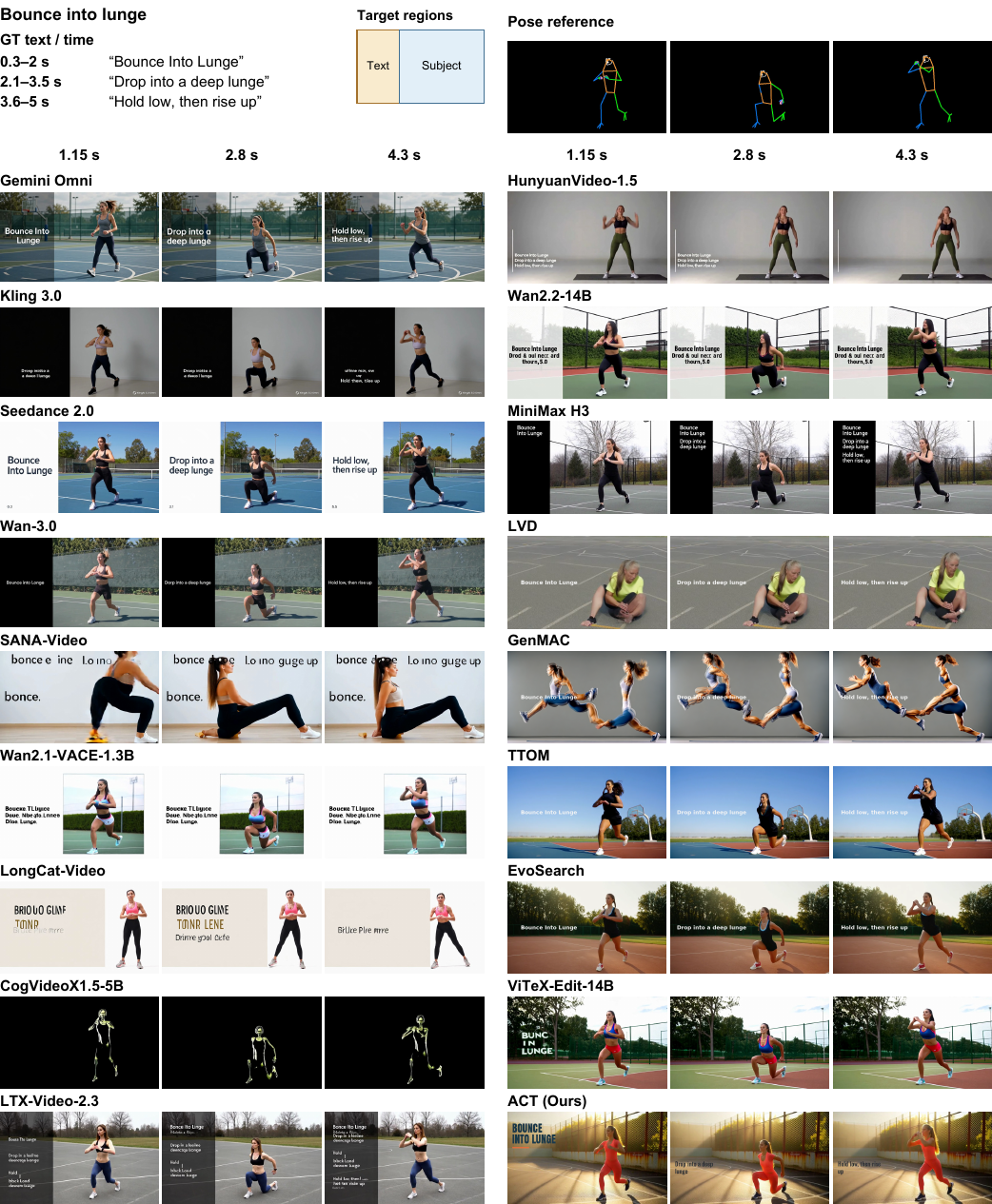}
\caption{\textbf{Temporal baseline comparison: Bounce into lunge.} All methods use the indicated timestamps, requested text, display intervals, and regions. The input pose sequence is provided only to methods that support pose or video conditioning (Tables~\ref{tab:baseline-native-config} and~\ref{tab:baseline-adapted-config}).}
\label{fig:baseline-temporal-fitness_03}
\end{figure*}

\paragraph{Baseline comparisons.}
Figs.~\ref{fig:baseline-temporal-teacup}--\ref{fig:baseline-temporal-fitness_03} show baseline comparisons on four IVBench requests. The grid displays three frames per method, with the requested text, display intervals, and spatial regions shown above it. Video comparisons are available on the \href{https://zhenbangdu.github.io/ACT-project-page/\#videos}{project page}.

\begin{figure*}[p]
  \centering

  \includegraphics[page=1,width=\linewidth]{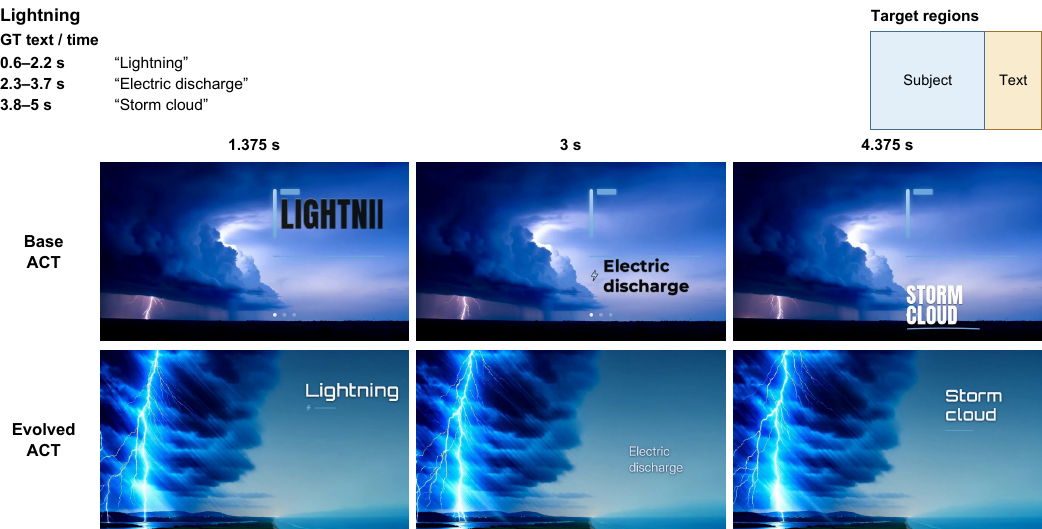}
  \caption{\textbf{Lightning.} Introduce lightning as an atmospheric electric discharge by showing a bright bolt flashing through dark storm clouds at night, naming the phenomenon and the clouds it illuminates. The orange box marks the incomplete target word in Base ACT.}
  \label{fig:evolution-science-18}

  \par\vspace{10pt}

  \includegraphics[page=2,width=\linewidth]{figures/evolution_cases_appendix.pdf}
  \caption{\textbf{Portuguese: Sol (Sun).} Introduce this language sample clearly, with the overlay text legible in its region.}
  \label{fig:evolution-language-39}

\end{figure*}

\paragraph{Evolution examples.}
We show three Base ACT and evolved ACT comparisons---lightning, Portuguese vocabulary for the sun, and testing a smoke alarm in Figs.~\ref{fig:evolution-science-18}--\ref{fig:evolution-safety-01}. Each example includes the target strings, display intervals, and spatial annotations.

\twocolumn[{%
\begin{center}
  \captionsetup{type=figure}
  \includegraphics[page=3,width=\textwidth]{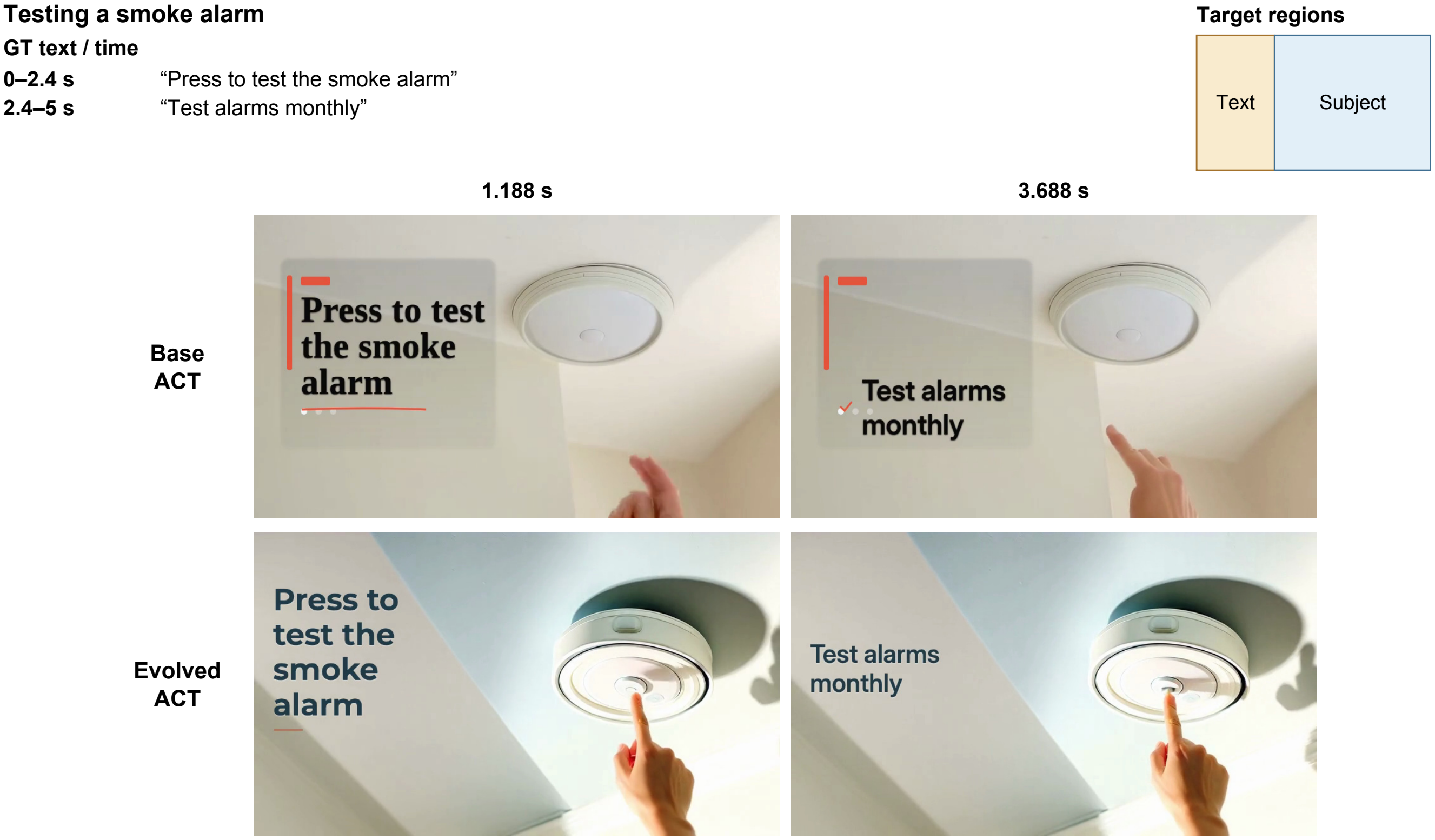}
  \captionof{figure}{\textbf{Testing a smoke alarm.} Demonstrate in a neutral, instructional manner how to test a ceiling-mounted smoke alarm by reaching up and pressing its central test button, while reminding the viewer to test alarms on a regular monthly cadence.}
  \label{fig:evolution-safety-01}
\end{center}%
}]

\FloatBarrier

\section{Reflector Prompts}
\label{sec:app-prompts}

We provide the two task-specific prompt templates used by the unified Reflector for dual evolution.
Boxes reproduce prompt excerpts; $[\ldots]$ marks omitted text, and whitespace is reflowed for readability.
Braced names denote runtime placeholders, and doubled braces represent literal JSON objects.

For harness evolution, the Reflector proposes reusable edits to the planning or rendering harness based on diagnostic profiles, failure exhibits, allowed surfaces, source text, and rejection feedback.
For generator evolution, the same Reflector proposes a targeted prompt edit for constructing a preference pair, expressed as a small program executed under a fixed primitive budget.

\Needspace{80pt}
\begin{tcolorbox}[actprompt,title={Reflector Prompt for Harness Evolution},title after break={Reflector Prompt for Harness Evolution (continued)},label={box:prompt-harness}]
\actpromptmeta{Instruction template}{Profile, integrity errors, failure exhibits, target menu, surface restrictions, current source, and prior feedback.}{JSON with \texttt{target}, \texttt{surface}, exact \texttt{find/replace} edits, and rationale.}
You are the Harness Reflector. Propose one reusable update to an allowed harness surface: renderer JavaScript, layout-agent instructions, or generation-planner instructions. Choose the surface whose responsibility matches the diagnosed failure, using the surface note below. Candidate harness edits are evaluated on stored raw footage; this search does not regenerate that footage or update generator weights. Planner edits change the contract or layout inferred during this evaluation. Accepted edits persist in the harness used for subsequent requests.
\par\smallskip{\normalfont\itshape\color{actPromptMuted}[\ldots]}\par\smallskip
\{profile\}
\par
\{integrity\}
\par
\{exhibits\}
\par
\{surf\_note\}
\par\medskip
YOUR TASK THIS ROUND. Decide for yourself which single dimension to attack, and say why. Choose the one you believe you can actually move with one patch, which is not always the largest one: a dimension is a good choice when the exhibits point at a specific mechanism you can name, and a poor choice when you would be guessing. State the dimension in the \texttt{\char34}target\texttt{\char34} field using exactly one of these names: \{menu\}. If the only name offered is \texttt{\char34}integrity\texttt{\char34}, the choice has already been made for you by the exception above.
\par\medskip
Your patch is accepted only if all three hold:
\par
- the target dimension improves;
\par
- the TOTAL number of failing items summed over every dimension listed above goes down, so a gain of six items in one dimension may cost at most five items spread over the others. Each dimension is counted in ITEMS on its own denominator, which is printed beside it: the two planner dimensions are measured on a smaller cohort than the renderer ones, so one item there is worth more rate than one item here;
\par
- no single dimension rises by more than \{collapse:.0\%\} of items, and no dimension that is already worse than it was at the start of this run gets worse still. Trading a little of one dimension for a lot of another is allowed and sometimes necessary. Wrecking one to win another is not, and a dimension you damage will have to be repaid before you are allowed to look elsewhere. A single patch may contain several edits, so if a fix needs a precondition changed as well as a mechanism -- for instance a guarantee that is applied to the wrong set of elements AND cannot measure them -- put both in the one patch, because a patch carrying only half of it will measure zero and be rejected.
\par\smallskip{\normalfont\itshape\color{actPromptMuted}[\ldots]}\par\smallskip
\{rules\}
\par\medskip
CURRENT SOURCE: \{bodies\}
\par\medskip
Return ONLY a JSON object, no prose and no markdown fence:
\par
\{\{\texttt{\char34}target\texttt{\char34}: \texttt{\char34}\textless{}one of \{menu\}\textgreater{}\texttt{\char34}, \texttt{\char34}why\_this\_dimension\texttt{\char34}: \texttt{\char34}\textless{}one sentence on why this one is the most movable right now\textgreater{}\texttt{\char34}, \texttt{\char34}surface\texttt{\char34}: \texttt{\char34}\textless{}one allowed surface from the surface note\textgreater{}\texttt{\char34}, \texttt{\char34}edits\texttt{\char34}: [\{\{\texttt{\char34}find\texttt{\char34}: \texttt{\char34}\textless{}exact existing text\textgreater{}\texttt{\char34}, \texttt{\char34}replace\texttt{\char34}: \texttt{\char34}\textless{}new text\textgreater{}\texttt{\char34}\}\}], \texttt{\char34}rationale\texttt{\char34}: \texttt{\char34}\textless{}one sentence on the mechanism\textgreater{}\texttt{\char34}\}\} Set \texttt{\char34}surface\texttt{\char34} to exactly one allowed name: renderer, layout\_agent, or generation\_planner. Every \texttt{\char34}find\texttt{\char34} must occur EXACTLY ONCE in the selected surface's source. Include enough surrounding text to be unique and copy it character for character. Listing headers are not source text and must not appear in a \texttt{\char34}find\texttt{\char34}. At most 6 edits; all edits must target the same surface.
\par
\{prior\}
\par\smallskip{\normalfont\itshape\color{actPromptMuted}[\ldots]}\par\smallskip
Audited design constraints. A patch that violates one is discarded regardless of its measurements:
\par
- no glyph outline: do not set -webkit-text-stroke to a non-zero width, and do not build a halo out of several stacked text-shadow layers
\par
- no panel over the subject: a backing panel may not be introduced across the middle of the frame
\par
- do not remove or rewrite text: a candidate showing fewer visible strings than the start is rejected
\par
- do not special-case a particular item id, brief, or string
\end{tcolorbox}

\Needspace{80pt}
\begin{tcolorbox}[actprompt,title={Reflector Prompt for Generator Evolution},title after break={Reflector Prompt for Generator Evolution (continued)},label={box:prompt-negative}]
\actpromptmeta{Instruction template}{The selected failure diagnosis and the preferred raw scene\textquotesingle s video prompt.}{A restricted program that edits the prompt, reuses the seed, generates once, and assigns \texttt{LOSER}.}
You construct HARD NEGATIVE examples for preference training of a text-to-video generator, using ONLY natural edits to the prompt (then re-generating). This generalizes a known-good recipe: for a \texttt{\char34}subject on the left vs right\texttt{\char34} failure, one flips the direction word (\texttt{\char34}left\texttt{\char34}-\textgreater{}\texttt{\char34}right\texttt{\char34}) and re-generates with the same seed, checkpoint, and decoding settings. This controls the generation inputs but does not guarantee that non-target visual attributes remain unchanged; the resulting pair must pass the downstream verification filters before admission. Your job is to find the analogous MINIMAL, NATURAL edit for THIS failure -- it need NOT be a direction word; invent whatever single wording change makes the failure appear (a spatial-relation phrase, a position/placement clause, a count, an ordering, an orientation, a \texttt{\char34}in the foreground/background\texttt{\char34} clause, etc.).
\par\medskip
FAILURE DIAGNOSIS (all you get about what went wrong):
\par
\{diagnosis\}
\par\medskip
THE WINNER PROMPT (the video WITHOUT the failure was generated from this -- edit a span of it):
\par
\{winner\_prompt\}
\par\medskip
REQUIREMENTS
\par
* The edit must be a SINGLE, natural, minimal change to the wording -- the kind a person would make by rephrasing one clause -- that causes the diagnosed failure to appear.
\par
* The generation inputs must differ only in the intervened prompt wording; reuse the seed and fixed generation settings.
\par
* Do NOT write a generic \texttt{\char34}make it worse\texttt{\char34} prompt. Touch exactly the one variable the diagnosis names and leave the rest of the prompt verbatim.
\par
* Prefer a replace on the exact offending span over inserting new sentences.
\par\medskip
\{contract\}
\par\smallskip{\normalfont\itshape\color{actPromptMuted}[\ldots]}\par\smallskip
You may call ONLY these three primitives. Nothing else exists.
\par\medskip
edit\_prompt(base=None, op=\texttt{\char34}insert\texttt{\char34}\textbar{}\texttt{\char34}delete\texttt{\char34}\textbar{}\texttt{\char34}replace\texttt{\char34}, span=\texttt{\char34}\textless{}exact substring\textgreater{}\texttt{\char34}, value=\texttt{\char34}\textless{}text\textgreater{}\texttt{\char34}) -\textgreater{} the edited prompt string. base=None edits the winner's prompt. `span` MUST be an exact substring of the text you edit. Make the SMALLEST edit that flips the named variable.
\par\medskip
seed(reuse=True) -\textgreater{} the winner's seed (matched-seed: keep this so only the prompt differs).
\par\medskip
generate(prompt=None, seed\_value=None) -\textgreater{} path to a generated .mp4 (fixed checkpoint/decoding).
\par\medskip
BUDGET: at most 4 primitive calls, at most 1 generate call.
\par\medskip
RULES
\par
* Emit a FLAT program: no imports/def/loops/comprehensions/attributes/subscripts.
\par
* You MUST call edit\_prompt at least once, then generate once, then assign the result to LOSER.
\par
* seed(reuse=True) -- matched seed, so the loser differs ONLY in the intervened wording.
\par
* Change the ONE causal variable the diagnosis names; keep every other word intact.
\par\medskip
Output ONLY the program text. No markdown fence, no commentary.
\end{tcolorbox}

\end{document}